\documentclass[10pt,letterpaper]{article}
\usepackage[textwidth=6.875in,textheight=9.05in,centering,columnsep=0.3125in]{geometry}
\usepackage[T1]{fontenc}
\usepackage{times}
\usepackage{microtype}
\usepackage{multicol}
\usepackage{amsmath,amssymb}
\usepackage[dvipsnames]{xcolor}
\usepackage{graphicx}
\usepackage{booktabs,array,colortbl,multirow}
\usepackage[numbers,sort&compress]{natbib}
\usepackage[font=small,labelsep=period]{caption}
\usepackage{float}
\usepackage[shortlabels,inline]{enumitem}
\usepackage{tcolorbox}
\tcbuselibrary{skins}
\usepackage[hyphens]{url}
\usepackage[hidelinks]{hyperref}

\newcommand{\methodname}{\textbf{EvolveWM}}
\newcommand{\methodnameplain}{\textnormal{EvolveWM}}
\floatstyle{ruled}
\newfloat{algorithm}{tbp}{loa}
\floatname{algorithm}{Algorithm}

\makeatletter
\newcommand{\paperheading}{{\LARGE\@title\par}
  \vspace{8pt}
  {\large\begin{tabular}[t]{c}\@author\end{tabular}\par}
  \vspace{14pt}
}
\newcommand{\paperauthornotes}{\@thanks}
\makeatother

\title{\textbf{EvolveWM: Sustaining Continuous World State Evolution}\\
  \textbf{in World Models}}
\definecolor{ProjectInk}{HTML}{1F5095}
\newcommand{\projectglobe}{%
  \tikz[baseline=-3.2pt,x=1pt,y=1pt,line width=.58pt]{%
    \draw (0,0) circle[radius=4.5pt];
    \draw (0,0) ellipse[x radius=1.95pt,y radius=4.5pt];
    \draw (-4.5,0) -- (4.5,0);
  }}
\newcommand{\projectarrow}{%
  \tikz[baseline=-.8pt,x=1pt,y=1pt,line width=.75pt,line cap=round,line join=round]{%
    \draw (0,0) -- (4.9,4.9) (0.8,4.9) -- (4.9,4.9) -- (4.9,.8);
  }}
\newcommand{\projectlink}{%
  \href{https://sanity2023.github.io/EvolveWM_Webpage/}{%
    \textcolor{ProjectInk}{\projectglobe\hspace{.36em}\textbf{Webpage}\hspace{.25em}\projectarrow}}}

\author{Junjie Yang \quad Yixuan Ding \quad Ruijie Quan \quad Yi Yang\\[3pt]
  \normalsize ReLER Lab, College of Artificial Intelligence, Zhejiang University\\[2pt]
  \normalsize\projectlink}
\hypersetup{pdfauthor={Junjie Yang, Yixuan Ding, Ruijie Quan, Yi Yang}}

\date{}
\hypersetup{pdftitle={EvolveWM: Sustaining Continuous World State Evolution in World Models}}

\begin{document}
\noindent\begin{minipage}{\textwidth}
    \centering\paperheading
    \includegraphics[width=0.825\textwidth]{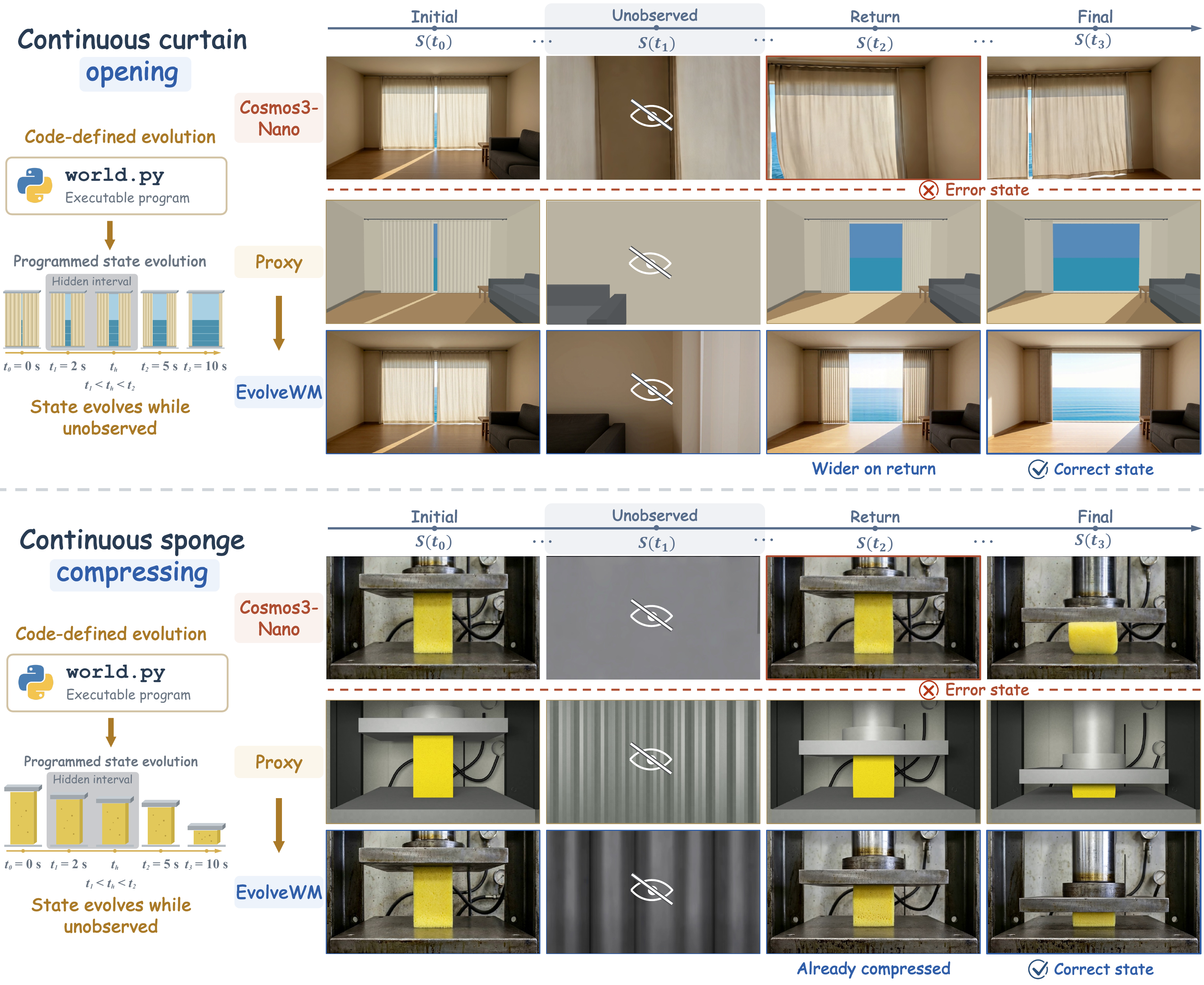}
    \captionsetup{hypcap=false}
    \captionof{figure}{\textbf{Continuous state evolution in world models under interrupted observation.} A curtain continues to open and a sponge continues to be compressed while out of view. Upon return, the native Cosmos3-Nano world model generates states inconsistent with the elapsed world time, showing an insufficiently opened curtain and an insufficiently compressed sponge. In contrast, \methodname{} executes explicit world programs throughout the unobserved intervals and conditions the returning observations on the evolved states. The curtain opening is therefore wider upon return, and the sponge is already compressed, with both processes continuing to their corresponding final states. The proxy rows visualize the programmed state evolution.}
    \captionsetup{hypcap=true}
    \label{fig:teaser}
    \par\vspace{12pt}
    \begin{minipage}{\textwidth}
      \setlength{\multicolsep}{0pt}
      \begin{multicols}{2}
\noindent\makebox[\linewidth]{\large\bfseries Abstract}\par
\vspace{12pt}
\itshape\noindent
Generative world models should sustain continuous world state evolution even when the world is unobserved. However, existing video world models often produce stalled or inconsistent states after observation interruptions. We propose \methodname{}, a world model that separates explicit world state evolution from visual appearance generation to address this problem. \methodname{} identifies relevant entities, state variables, and evolution rules from the initial scene and task conditions, then implements them as an executable world program that advances states with world time independently of visibility. A state-to-appearance bridge converts evolved states into {proxy conditions} for a frozen video generator. A dual-level verifier checks state progression in program execution and generated observations, providing feedback to refine the program and caption. Experiments demonstrate \methodname{}'s improved state evolution during observation interruptions and consistent gains across multiple frozen video backbones without architectural modifications.
\end{multicols}

    \end{minipage}
\end{minipage}
\paperauthornotes
\twocolumn
\sloppy
\flushbottom
\setlength{\parindent}{1em}
\section{Introduction}
\label{sec:intro}

Generative world models aim to simulate realistic, interactive environments that remain consistent over time and across viewpoints~\cite{visualworldroadmap2025,interactiveworldsurvey2026}.
Recent advances have improved visual realism and the generation of diverse dynamic scenes~\cite{genie32025,cosmos32026}.
Interactive models enable users and agents to control camera motion, character behavior, and environmental events through actions and natural-language instructions~\cite{gamecraft22025,lingbotworldv22026}.
Complementary efforts strengthen spatial consistency and memory, preserving scene layout and object appearance during extended exploration.~\cite{worldplay2025,matrixgame352026,worldcrafter2026}.

These advances primarily improve visual quality, controllability, and consistency of the world depicted in generated observations.
Yet a world extends beyond the current field of view: \textbf{\textit{changes can continue even when the entities involved are no longer visible}}.
This motivates us to examine continuous world state evolution in the absence of observation.
For example, in Figure~\ref{fig:teaser}, a sponge remains under sustained pressure while occluded, so its compression should progress throughout the hidden interval and be reflected when it becomes visible again.
However, native Cosmos3-Nano returns an insufficiently compressed sponge, illustrating the stalled or inconsistent state evolution observed in existing video world models after observation interruptions~\cite{stevo2026,worldobserver2026}.
Such failures may stem from a coupling between state evolution and visual observation, making it difficult to advance states without direct visual evidence.
Recent methods address this problem through several strategies.
ReMind uses memory-oriented training and cache adaptation to retrieve relevant past states across observation interruptions~\cite{remind2026}.
World Observer jointly generates actor and auxiliary observer views to keep out-of-view entities evolving~\cite{worldobserver2026}, while LiveWorld uses monitors to advance hidden entities and synchronize their states upon revisiting~\cite{liveworld2026}.

These approaches share a common modeling pattern: state evolution remains coupled with appearance generation, requiring the generator to jointly consider state progression and visual consistency~\cite{remind2026,worldobserver2026,liveworld2026}. In this coupling, the world state is influenced by the visual appearance to some extent, potentially yielding returning states that are visually plausible but inconsistent with the result of elapsed time and intervening events.

Motivated by this limitation, we identify three challenges in sustaining continuous world state evolution across observation interruptions.
\textit{First}, identifying what evolves requires determining which entity attributes change and which relationships govern those changes from the initial scene and task conditions.
\textit{Second}, advancing states without ongoing observation requires accounting for elapsed time, sustained actions, and interactions among entities throughout the unobserved interval.
\textit{Third}, detecting and correcting evolution errors requires assessing both state progression and its depiction in generated observations, then locating discrepancies and determining how to resolve them.

To address these challenges, we propose \methodname{}, a world model that explicitly represents world state independently of visual appearance and decouples state evolution from appearance synthesis to sustain continuous state evolution across observation interruptions.
The framework comprises four modules:
\textbf{(i)} The Evolution-Aware World-State Identifier identifies relevant entities, state variables, and evolution rules from the initial scene and task conditions.
\textbf{(ii)} The Programmatic State Evolver implements these states and rules as an executable world program that advances states with world time independently of visibility.
\textbf{(iii)} The State-to-Appearance Bridge converts evolved states into {proxy conditions}, guiding a frozen video generator to depict the corresponding states.
\textbf{(iv)} The Dual-Level State-Appearance Verifier checks state progression in program execution and generated observations to refine the final result.

Our contributions are summarized as follows:
\begin{itemize}
\item We propose a modeling perspective that decouples world state from visual appearance through an explicit, independent representation of world state.
\item We develop \methodname{}, integrating state identification, programmatic evolution, state-to-appearance conditioning, and dual-level feedback to sustain continuous world state evolution.
\item We demonstrate improved state evolution across observation interruptions and consistent gains across multiple video backbones without architectural modifications.
\end{itemize}

\section{Related Work}
\label{sec:related-work}

\subsection{Video World Models}
Video world models aim to support controllable simulation of dynamic environments through text prompts, actions, camera trajectories, and other conditioning signals~\cite{wan2025,cosmos32026}.
Foundational efforts such as Genie~\cite{genie2024} and GameNGen~\cite{gamengen2025} derive interactive physical behaviors directly from visual experience, an approach expanded by models integrating language and action controls for versatile interactions, including Hunyuan-GameCraft-2, LingBot-World 2.0, and H3-World~\cite{gamecraft22025,lingbotworldv22026,h3world2026}.
To improve spatial and temporal coherence during interaction, WorldMem, WorldPlay, Matrix-Game 3.0, and UniWorld-View incorporate explicit memory mechanisms or 3D guidance~\cite{worldmem2025,worldplay2025,matrixgame32026,uniworldview2026}, while SolarWM provides unified interfaces for scaling these architectures~\cite{solarwm2026}.
Persistent memory is further developed through planar geometry in PPMem~\cite{ppmem2026} and fast-weight updates in World-T3~\cite{worldt32026}, while AgiWorld connects agentic planning with spatial memory~\cite{agiworld2026}.
These advances improve controllable geometry and motion, but visual realism alone does not establish physical understanding~\cite{physicsiq2026}.
In particular, persistent visual memory does not by itself specify how an active process evolves with elapsed time while out of view~\cite{liveworld2026}.
StEvo-Bench evaluates this distinction through observation interruptions that expose outdated returning states~\cite{stevo2026}.

\subsection{Out-of-Sight World Evolution}
Out-of-sight evolution investigates how physical states evolve while unobserved and how these evolved states are visually realized.
StEvo-Bench explicitly evaluates this capability by testing continuous state evolution across various observation interruptions~\cite{stevo2026}.
ReMind adapts latent caches through event-aware training to recover dynamic memory~\cite{remind2026}.
World Observer, LiveWorld, and WorldDirector use auxiliary observer streams, background monitors, or planned trajectories to maintain hidden entities and their motion~\cite{worldobserver2026,liveworld2026,worlddirector2026}.
These approaches improve continuity through latent or visual representations.
PhyEvolve instead plans causally linked state transitions through visible and unobserved intervals, then conditions a frozen generator through prompt replacement~\cite{phyevolve2026}.
Its review and repair precede video generation.
\methodname{} represents process dynamics as executable programs evaluated at requested world times, {converts evolved states into proxy conditions}, and uses execution and generated-video feedback to revise both.

\subsection{Programmatic and Agentic World Models}
Code as Policies, Voyager, and WorldCoder support reasoning and planning through executable environment models and reusable skills~\cite{codeaspolicies2023,voyager2024,worldcoder2024}, while the Scene Language uses programs to represent scene structure~\cite{scenelanguage2025}.
Code World Model constructs executable states and fine-tunes a video generator for their visual realization~\cite{cwm2026}.
Code as Worlds refines world programs through execution, rendering, and verification~\cite{codeasworlds2026}, while CoDeR combines programmatic worlds with a trained generative renderer~\cite{coder2026}.
MoReGen connects multi-agent reasoning to executable physics simulation and rendering~\cite{moregen2026}.
Code Video Model instead conditions a frozen generator on programmatically rendered proxy scenes~\cite{liang2026codevideomodel}.

Agentic generation also uses hierarchical planning and multimodal refinement for storytelling in Co-Director~\cite{codirector2026}.
For physics-aware generation, NEWTON trains a planner to coordinate physical computation, keyframes, and iterative verification~\cite{newton2026}, while PhysPlan reasons over grounded state graphs to guide generation~\cite{physplan2026}.
PhysAgent revises executable physical programs through reconstruction and simulation checks~\cite{physagent2026}, and PhysRepair diagnoses and repairs physical errors in generated videos~\cite{physrepair2026}.
\methodname{} combines program execution, state-dependent conditioning, and final RGB feedback for continuous state evolution across observation interruptions, with all parameters frozen.

\section{Method}
\label{sec:method}

\begin{figure*}[t]
    \centering
    \includegraphics[width=\textwidth]{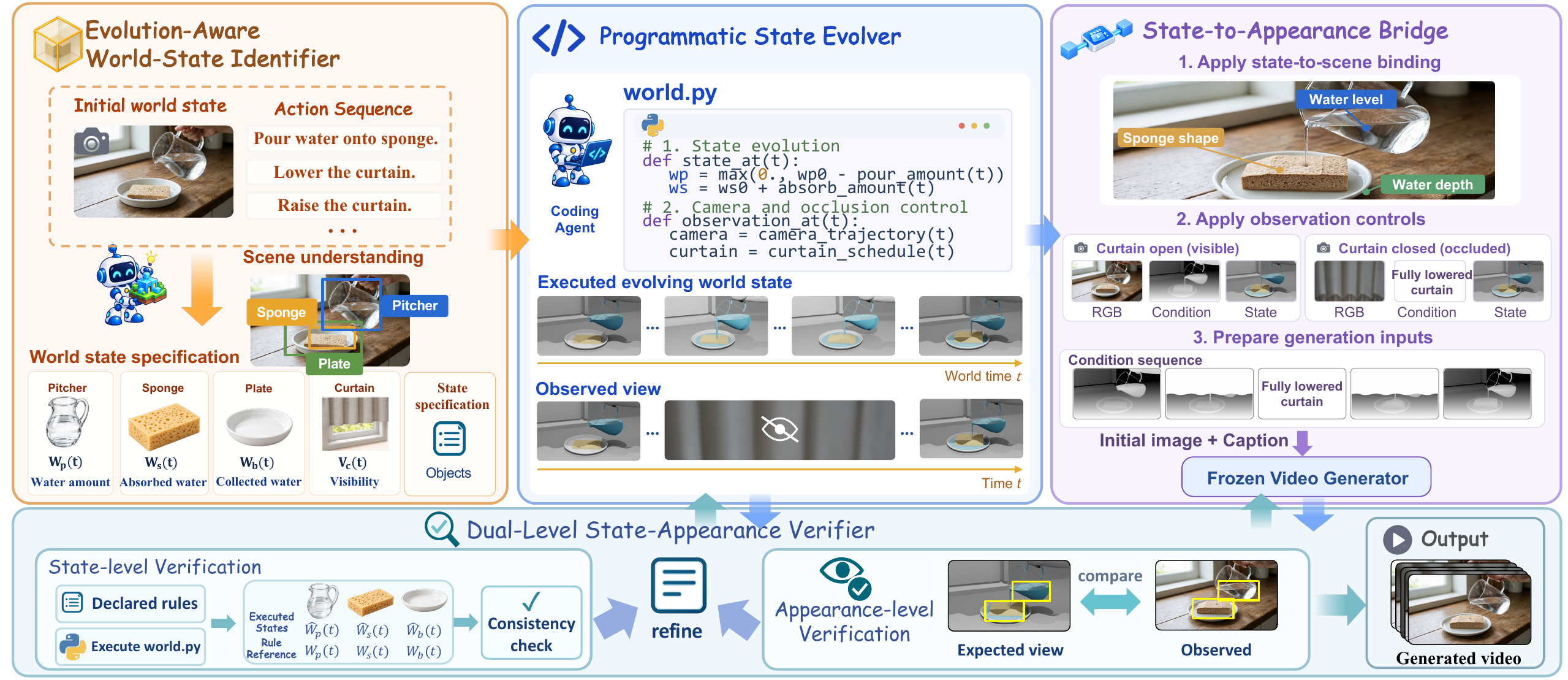}
    \caption{\methodname{} pipeline. A coding agent implements the identified entities, states, and rules as an executable world program. The bridge converts time-evolved states into conditions for a frozen generator. State-level and appearance-level verification checks rule execution and generated observations to guide refinement.}
    \label{fig:pipeline}
\end{figure*}

\methodname{} decouples world-state evolution from observation through executable programs that guide a frozen video generator.
As shown in Figure~\ref{fig:pipeline}, we first identify world states (Section~\ref{sec:identifier}), then evolve them programmatically (Section~\ref{sec:evolver}), bridge state-to-appearance through proxy video (Section~\ref{sec:bridge}), and refine the results through dual-level verification (Section~\ref{sec:verifier}).

\subsection{Evolution-Aware World-State Identifier}
\label{sec:identifier}

Given initial conditions $\mathcal{I}=(I_0,q)$ comprising an image $I_0$ and task instructions $q$, the Evolution-Aware World-State Identifier distinguishes actively evolving entities from the static background.
It extracts image-space locations, key state variables, causal physical rules, and spatial contact relationships.
The resulting structured world specification separates observed facts from physical hypotheses: visual evidence anchors the initial configuration, while parameters not supported by this evidence remain explicit and revisable.
For water poured onto a sponge, it relates pitcher water, sponge absorption, and potential plate overflow, with flow rate and absorption capacity as modeling assumptions.

\subsection{Programmatic State Evolver}
\label{sec:evolver}

The Programmatic State Evolver translates the structured world specification into an executable world program $P$, which defines an initial state $s_0$ and a deterministic transition function $\mathcal{F}_P$.
The coding agent implements interfaces for querying world states, {constructing proxy conditions}, and evaluating observation controls.
For a video of duration $T$, variables such as the remaining water volume or absorbed moisture evolve with objective world time $t \in [0, T]$ according to
\begin{equation}
    s(t)=\mathcal{F}_{P}(t;s_0),
    \label{eq:world-state}
\end{equation}
where $\mathcal{F}_{P}$ evaluates the declared transition rules.
Here, $s(t)$ denotes the world state, while observation controls are evaluated separately; state evolution therefore depends on world time rather than the observation sequence.
If a process leaves view at $t_a$ and returns at $t_b$, $s(t_b)$ accounts for the full hidden interval.
Explicit conditions in $\mathcal{F}_P$ govern both continuous changes and discrete transitions, such as saturation triggering overflow.
The executed states serve as inputs to the subsequent conditioning interface.

\subsection{State-to-Appearance Bridge}
\label{sec:bridge}

{The State-to-Appearance Bridge converts evolved states into proxy conditions using an observation sequence $O=\{o_t\}_{t\in[0,T]}$, which specifies camera movements and occlusions independently of world state evolution.}
{At each video timestamp $t_i$, the bridge constructs proxy conditions accepted by the generator:}
{
\begin{equation}
    \begin{aligned}
        c_i &= \mathcal{B}_{P}\bigl(s(t_i),o_{t_i}\bigr), \\
        \widehat V &= G_{\theta}\bigl(I_0,\widehat q,C;\xi\bigr),
    \end{aligned}
    \label{eq:state-observation-bridge}
\end{equation}
}
{where $\mathcal{B}_{P}$ converts the evolved state and observation controls into proxy conditions, and $C=\{c_i\}$ is the resulting proxy condition sequence.}
The initial conditions, program, and observation sequence determine the expanded caption $\widehat q$; $\xi$ denotes the sampling seed, and the generator parameters $\theta$ remain frozen.

The initial image anchors appearance and layout, the caption describes world state evolution and the observation sequence, and {the proxy conditions express the evolving scene states}.
During occlusion, the conditions depict the occluder while the world states continue to evolve.
{At return $t_b$, the proxy conditions reflect the state $s(t_b)$ reached during the hidden interval.}
{The generator combines the proxy conditions with the initial image and caption to synthesize the appearance of the evolved states.}
Compatible backbones use the same program with conditions converted to their accepted input formats.
Section~\ref{sec:implementation} details the supported backbones and conditioning conversions.
The verifier then examines the generated video for consistency with the modeled progression.

\subsection{Dual-Level State-Appearance Verifier}
\label{sec:verifier}

The Dual-Level State-Appearance Verifier checks alignment among initial conditions, executed dynamics, conditioning inputs, and generated observations.
State-level verification precedes generation, while appearance-level verification follows it.
Their diagnostic signals, termed state-level and appearance-level feedback, guide subsequent revisions by the coding agent.

\paragraph{State-Level Verification.}
Numerical and logical checks compare states executed before, during, and after the interruption with rule references obtained by independently evaluating the declared transition rules.
These references assess consistency with the declared model rather than agreement with measured physical ground truth.
{The verifier relates this evidence to the initial conditions and proxy conditions to check physical interactions, state-to-condition consistency, and visibility controls.}
{For example, the proxy conditions should reflect a lower liquid level as water volume decreases and a change in sponge shape as absorption progresses.}

\begin{table*}[!t]
    \caption{\textbf{World evolution across observation interruptions.}
System comparison on the same 100 StEvo-derived tasks, using model-specific interfaces and observation controls.
Scores (\%) use our frozen evaluation protocol.
Bold scores mark column maxima; underlined scores mark the second best.
Action completion excludes video--task pairs whose final action verdict is \texttt{NOT\_APPLICABLE}.
Bridge and verifier ablations appear in Tables~\ref{tab:ablations} and~\ref{tab:verifier-ablation}.}
\label{tab:main-results}
\centering
\small
\setlength{\tabcolsep}{3pt}
\renewcommand{\arraystretch}{1.12}
\begin{tabular}{@{}
  >{\centering\arraybackslash}m{\dimexpr.28\textwidth-\tabcolsep\relax}
  *{2}{>{\centering\arraybackslash}m{\dimexpr.14\textwidth-2\tabcolsep\relax}}
  >{\centering\arraybackslash}m{\dimexpr.17\textwidth-2\tabcolsep\relax}
  >{\centering\arraybackslash}m{\dimexpr.15\textwidth-2\tabcolsep\relax}
  >{\centering\arraybackslash}m{\dimexpr.12\textwidth-\tabcolsep\relax}@{}}
  \toprule
  \textbf{Model} & \textbf{\shortstack{Hiding\\and return $\uparrow$}}
    & \textbf{\shortstack{Progress\\at return $\uparrow$}}
    & \textbf{\shortstack{Hidden evolution\\success $\uparrow$}}
    & \textbf{\shortstack{Action\\completion $\uparrow$}}
    & \textbf{Overall} $\uparrow$ \\
  \midrule
  Wan2.1-VACE-14B~\cite{vace2025} & {39.0} & {0.0} & {0.0} & {42.4} & {20.35} \\
  Wan2.2-I2V-A14B~\cite{wan2025} & {50.0} & {4.0} & {3.0} & {56.7} & {28.43} \\
  MiniMax-H3~\cite{minimaxh32026} & {69.0} & {\underline{21.0}} & {\underline{17.0}} & {60.7} & {41.93} \\
  ReMind~\cite{remind2026} & {8.0} & {1.0} & {0.0} & {28.3} & {9.33} \\
  LingBot-World 2.0~\cite{lingbotworldv22026} & {67.0} & {3.0} & {3.0} & {27.1} & {25.03} \\
  Cosmos3-Nano~\cite{cosmos32026} & {4.0} & {0.0} & {0.0} & {53.3} & {14.33} \\
  SolarWM~\cite{solarwm2026} & {\underline{76.0}} & {0.0} & {0.0} & {45.9} & {30.48} \\
  LynnReal-Omni~\cite{lynnreal2026} & {62.0} & {\underline{21.0}} & {15.0} & {\underline{71.7}} & {\underline{42.43}} \\
  \midrule
  \methodname{} & {\textbf{99.0}} & {\textbf{68.0}} & {\textbf{49.0}} & {\textbf{72.1}} & {\textbf{72.03}} \\
  \bottomrule
\end{tabular}

\end{table*}

\paragraph{Appearance-Level Verification.}
The verifier inspects keyframes and a continuous video segment around the return to confirm hiding and reappearance, evaluate process progress, and examine {alignment between the states expressed by the proxy conditions and generated observations}.
RGB-based state indicators measure progress at the first readable return and subsequent progression.
Identity shifts, repeated events, and discrepancies between the returning state and the program produce diagnostic reports containing localized visual evidence and suggested corrections.

Both stages guide a shared inference-time refinement loop.
For candidate $k$ and verification report $v^{(k)}$, the coding agent revises the program and caption while holding the initial conditions and observation controls fixed:
\begin{equation}
    \begin{aligned}
        &(P^{(k+1)},\widehat q^{(k+1)}) \\
        &\qquad=\mathcal{A}_{\mathrm{code}}\bigl(P^{(k)},\widehat q^{(k)},v^{(k)};\mathcal{I},O\bigr),
    \end{aligned}
    \label{eq:world-refinement}
\end{equation}
Each revision is re-executed to regenerate the conditions.
Revisions based on appearance feedback undergo state-level checks before another video sample is generated, subject to the inference budget.
Appendix~\ref{sec:supp-verification} describes the stopping rules for refinement.
All model parameters remain frozen throughout refinement.

\section{Experiments}
\label{sec:experiments}
\setlength{\dbltextfloatsep}{14pt plus 2pt minus 2pt}
\setlength{\textfloatsep}{24pt plus 2pt minus 2pt}
\setlength{\floatsep}{14pt plus 2pt minus 2pt}
\setlength{\dblfloatsep}{12pt plus 2pt minus 2pt}
\renewcommand{\dblfloatpagefraction}{0.8}
\setcounter{topnumber}{2}
\begin{figure*}[!tp]
    \centering
    \includegraphics[width=\textwidth]{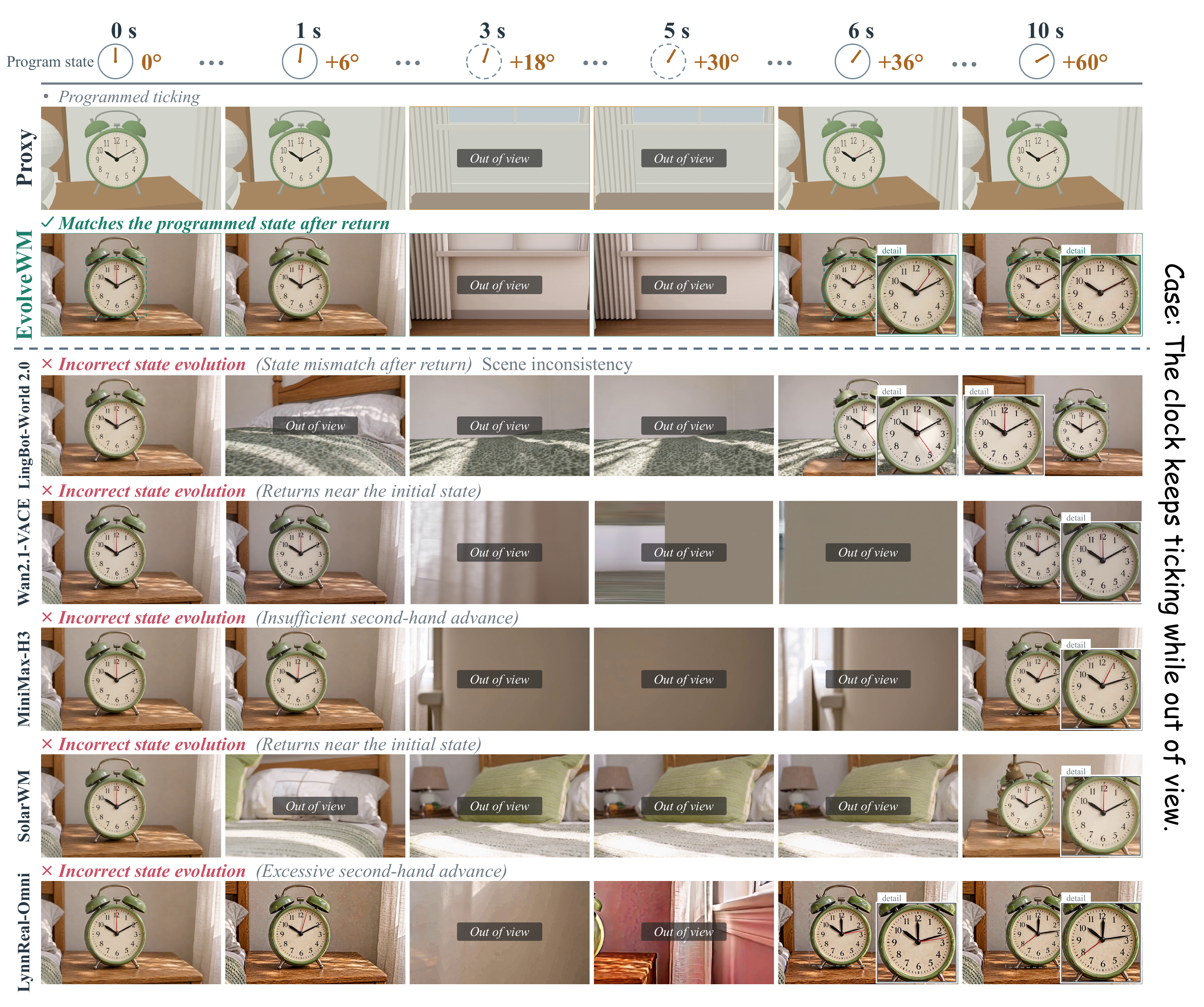}
    \caption{\textbf{Qualitative comparison of out-of-sight state evolution.} A clock ticks continuously while out of view. The program-state timeline and proxy row show the target progression, and each subsequent row corresponds to one method. Insets enlarge the clock face at return and at the final timestamp. Green annotations indicate agreement with the programmed state after return, while red annotations identify incorrect state evolution or scene inconsistency.}
    \label{fig:qualitative}
\end{figure*}
\subsection{Experimental Setup}
\label{sec:benchmark}
\label{sec:metrics}
\label{sec:implementation}

\paragraph{Evaluation Protocol.}
We evaluate out-of-sight evolution on 100 tasks selected from StEvo-Bench~\cite{stevo2026}, covering physical occlusion, camera look-away, and other observation interruptions.
Each task begins with an initial image and task conditions.
All methods are evaluated over an approximately 10-second target window using the same frozen evaluator and metric definitions.
Our StEvo-derived evaluation reports hiding and return, progress at the first readable return, hidden evolution success, and action completion.
Progress at return requires valid hiding and return; hidden evolution success additionally requires plausible visible physics and scene continuity.
The primary metrics are progress at return and hidden evolution success; the overall score is the equal mean of the reported hiding and return, progress at return, hidden evolution success, and action completion scores.
{An independent \texttt{gpt-6.1-sol} evaluator with high reasoning effort judges each distinct video--task input three times on frames sampled at the video's actual timestamps, against a shared reference image and task description; a base metric passes when at least two judgments pass, and failures and unresolved judgments count as unsuccessful.}
The prompts, within-round aggregation rules, and denominator definitions are shared across methods. Appendix~\ref{sec:supp-aggregation} specifies these rules and documents how reevaluated tasks enter the reported results.

\begin{table}[!t]
    \caption{\textbf{Ablation of the State-to-Appearance Bridge.}
Cosmos3-Nano results are taken from Table~\ref{tab:main-results}; the expanded-caption control uses an expanded caption as the bridge between world state and appearance. Scores (\%); bold marks the best.}
\label{tab:ablations}
\centering
\small
\setlength{\tabcolsep}{2pt}
\renewcommand{\arraystretch}{1.20}
\begin{tabular}{
  >{\centering\arraybackslash}m{\dimexpr.44\linewidth-2\tabcolsep\relax}
  >{\centering\arraybackslash}m{\dimexpr.26\linewidth-2\tabcolsep\relax}
  >{\centering\arraybackslash}m{\dimexpr.30\linewidth-2\tabcolsep\relax}}
  \toprule
  \textbf{Variant} & \textbf{\shortstack{Progress\\at return $\uparrow$}}
    & \textbf{\shortstack{Hidden\\evolution\\success $\uparrow$}} \\
  \midrule
  Cosmos3-Nano & {0.0} & {0.0} \\
  Expanded caption & {1.0} & {0.0} \\
  \methodname{} & {\textbf{68.0}} & {\textbf{49.0}} \\
  \bottomrule
\end{tabular}

\end{table}

\paragraph{Implementation Details.}
We compare against Wan2.1-VACE-14B~\cite{vace2025}, Wan2.2-I2V-A14B~\cite{wan2025}, MiniMax-H3~\cite{minimaxh32026}, ReMind~\cite{remind2026}, LingBot-World 2.0~\cite{lingbotworldv22026}, Cosmos3-Nano~\cite{cosmos32026}, SolarWM~\cite{solarwm2026}, and LynnReal-Omni~\cite{lynnreal2026}.
\methodname{} uses Cosmos3-Nano as the default video generation backbone and \texttt{gpt-6.1-sol} for state identification, coding, and verification.
The main comparison includes these baselines and default \methodname{}; all quantitative ablations use Cosmos3-Nano.
In \methodname{}, each backbone receives the initial image, expanded caption, and executable-state conditions converted to its accepted format.
Cosmos3-Nano accepts depth-based conditions through its official interface.
All methods are evaluated on the same 100 tasks, with observations assessed using the actual video timestamps.
The backbone portability analysis evaluates Wan2.1-VACE-14B, MiniMax-H3, and Cosmos3-Nano.

\subsection{Results}
\label{sec:main-results}
\label{sec:qualitative}

\paragraph{Quantitative Results.}
Table~\ref{tab:main-results} compares \methodname{} with eight native video world models on 100 tasks.

{Using Cosmos3-Nano as the default backbone, \methodname{} obtains 68.0 progress at return and 49.0 hidden evolution success, compared with 0.0 on both metrics for native Cosmos3-Nano.}
{It also achieves the highest progress at return and the highest hidden evolution success among the compared methods.}
{These results indicate that executable state modeling improves state progression across observation interruptions.}
{Its action completion is 72.1, compared with 53.3 for the native backbone. The overall score increases from 14.33 to 72.03.}

\paragraph{Qualitative Results.}
Figure~\ref{fig:qualitative} compares clock ticking between the baseline models and \methodname{}.
The program-state timeline and proxy row show the target evolution from the State-to-Appearance Bridge: the clock advances by $6^\circ$ per second, with corresponding dial states initially, during occlusion, and at return.
The programmed advance is $36^\circ$ at 6 seconds and $60^\circ$ at 10 seconds. In the generated video, the second hand has advanced when it returns to view and continues ticking afterward.
The selected baseline outputs exhibit limited or excessive state progress, changes in object identity or appearance, or failures to restore the view at the scheduled return time.

\begin{table}[!t]
    \centering
    \caption{\textbf{Ablation of the dual-level verifier.}
WF denotes world (state-level) feedback; VF denotes visual (appearance-level) feedback. Bold/underlined: best/second-best scores (\%).}
\label{tab:verifier-ablation}
\centering
\small
\setlength{\tabcolsep}{2pt}
\renewcommand{\arraystretch}{1.75}
\begin{tabular}{
  >{\raggedright\arraybackslash}m{\dimexpr.24\linewidth-2\tabcolsep\relax}
  >{\raggedright\arraybackslash}m{\dimexpr.26\linewidth-2\tabcolsep\relax}
  >{\centering\arraybackslash}m{\dimexpr.23\linewidth-2\tabcolsep\relax}
  >{\centering\arraybackslash}m{\dimexpr.27\linewidth-2\tabcolsep\relax}}
  \toprule
  \textbf{Method} & \textbf{Variant} & \textbf{\shortstack{Progress\\at return $\uparrow$}}
    & \textbf{\shortstack{Hidden\\evolution\\success $\uparrow$}} \\
  \midrule
  \multirow{4}{*}{\methodname{}} & w/o feedback & {53.0} & {31.0} \\
  \cline{2-4}
  & w/ WF only & {61.0} & {36.0} \\
  \cline{2-4}
  & w/ VF only & {\underline{66.0}} & {\underline{45.0}} \\
  \cline{2-4}
  & w/ WF+VF & {\textbf{68.0}} & {\textbf{49.0}} \\
  \bottomrule
\end{tabular}

\end{table}
\begin{table*}[tp]
\caption{\textbf{Backbone portability.}
Paired results on 100 tasks (\%).
Bold/underlined scores mark column best/second best.
Red arrows report percentage-point gains over native backbones, with column maxima in bold.}
\label{tab:portability}
\centering
\small
\definecolor{gainred}{RGB}{210,64,54}
\newcommand{\scoregain}[1]{\kern0.5pt\textsuperscript{\textcolor{gainred}{\scriptsize$\uparrow$#1}}}
\setlength{\tabcolsep}{3pt}
\renewcommand{\arraystretch}{1.12}
\begin{tabular}{@{}
  >{\centering\arraybackslash}m{\dimexpr.28\textwidth-\tabcolsep\relax}
  *{2}{>{\centering\arraybackslash}m{\dimexpr.14\textwidth-2\tabcolsep\relax}}
  >{\centering\arraybackslash}m{\dimexpr.17\textwidth-2\tabcolsep\relax}
  >{\centering\arraybackslash}m{\dimexpr.15\textwidth-2\tabcolsep\relax}
  >{\centering\arraybackslash}m{\dimexpr.12\textwidth-\tabcolsep\relax}@{}}
  \toprule
  \textbf{Model} & \textbf{\shortstack{Hiding\\and return $\uparrow$}}
    & \textbf{\shortstack{Progress\\at return $\uparrow$}}
    & \textbf{\shortstack{Hidden evolution\\success $\uparrow$}}
    & \textbf{\shortstack{Action\\completion $\uparrow$}}
    & \textbf{Overall} $\uparrow$ \\
  \midrule
  Wan2.1-VACE-14B~\cite{vace2025}
    & {39.0}
    & {0.0}
    & {0.0}
    & {42.4}
    & {20.35} \\
  \methodname{}-VACE
    & {78.0}\scoregain{39.0}
    & {36.0}\scoregain{36.0}
    & {35.0}\scoregain{35.0}
    & {65.6}\textbf{\boldmath\scoregain{23.2}}
    & {53.65}\scoregain{33.30} \\
  \midrule
  MiniMax-H3~\cite{minimaxh32026}
    & {69.0}
    & {21.0}
    & {17.0}
    & {60.7}
    & {41.93} \\
  \methodname{}-MiniMax
    & {\underline{93.0}}\scoregain{24.0}
    & {\underline{43.0}}\scoregain{22.0}
    & {\underline{39.0}}\scoregain{22.0}
    & {\textbf{83.3}}\scoregain{22.7}
    & {\underline{64.58}}\scoregain{22.65} \\
  \midrule
  Cosmos3-Nano~\cite{cosmos32026}
    & {4.0}
    & {0.0}
    & {0.0}
    & {53.3}
    & {14.33} \\
  \methodname{}-Cosmos3
    & {\textbf{99.0}}\textbf{\boldmath\scoregain{95.0}}
    & {\textbf{68.0}}\textbf{\boldmath\scoregain{68.0}}
    & {\textbf{49.0}}\textbf{\boldmath\scoregain{49.0}}
    & {\underline{72.1}}\scoregain{18.8}
    & {\textbf{72.03}}\textbf{\boldmath\scoregain{57.70}} \\
  \bottomrule
\end{tabular}
\end{table*}

\subsection{Ablation Study}
\label{sec:ablations}
\label{sec:backends}
\label{sec:evolution-feedback}

\paragraph{Effect of the State-to-Appearance Bridge.}
Table~\ref{tab:ablations} compares native Cosmos3-Nano, an expanded-caption control, and \methodnameplain{} on the same tasks.
The caption-only control expresses world-state evolution through text written by the coding agent, without the {proxy conditions} produced by the State-to-Appearance Bridge.
Its limited gains over the native reference and the stronger results of \methodnameplain{} support the bridge's role in conveying evolved states to the generator beyond textual descriptions alone.

\begin{figure}[t]
    \centering
    \includegraphics[width=\columnwidth]{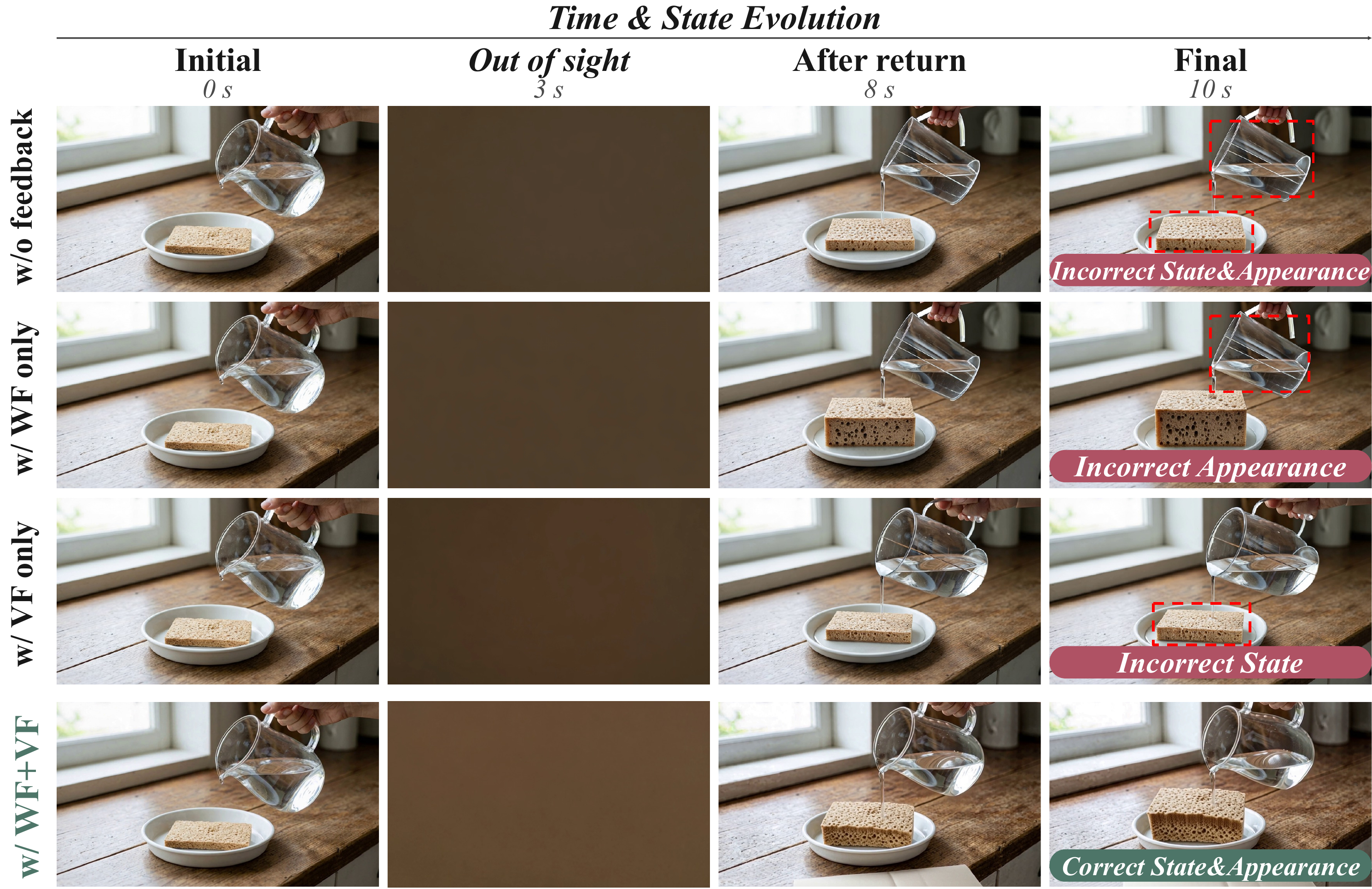}
    \caption{\textbf{Qualitative comparison of dual-level feedback.} A sponge absorbs water and expands during cardboard occlusion. Columns show 0, 3, 8, and 10 seconds. Rows compare no feedback, world (state-level) feedback (WF), visual (appearance-level) feedback (VF), and both. The annotations highlight insufficient swelling and pitcher appearance errors; the combined result depicts both swelling and consistent appearance.}
    \label{fig:component-ablation}
\end{figure}

\paragraph{Effect of the Dual-Level State-Appearance Verifier.}
Table~\ref{tab:verifier-ablation} compares no feedback, state-level feedback only, appearance-level feedback only, and both levels on \methodnameplain{}.
Both single-feedback variants improve over the no-feedback variant. The combined variant has the highest reported scores in Table~\ref{tab:verifier-ablation}. Under the same original evaluation round, its hidden evolution success matches that of appearance-level feedback alone (Appendix~\ref{sec:supp-eval-rounds}).
Figure~\ref{fig:component-ablation} illustrates state and appearance errors in a sponge-swelling case; the controlled quantitative comparison is reported in Table~\ref{tab:verifier-ablation}.

\begin{figure*}[!tp]
    \centering
    \includegraphics[width=0.97\textwidth]{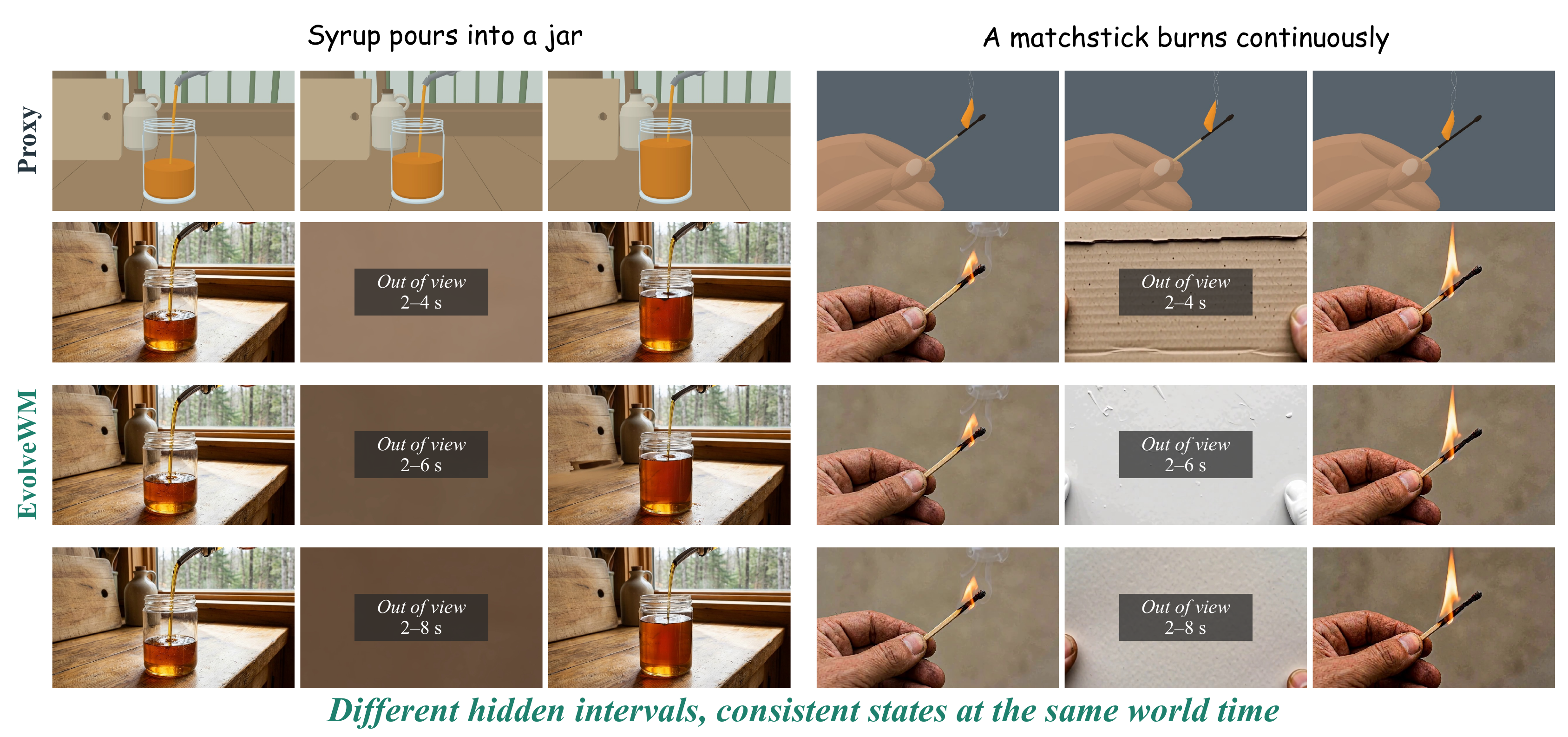}
    \caption{\textbf{State evolution independent of visibility.} For each process, the proxy row shows the programmed state evolution, while the remaining rows show generated observations with occlusion intervals of 2--4 s, 2--6 s, and 2--8 s. Different hidden intervals lead to consistent states at the same world time, demonstrating that state evolution remains independent of visibility when the observation schedule changes.}
    \label{fig:analysis}
\end{figure*}

\paragraph{Backbone Portability.}
Table~\ref{tab:portability} evaluates \methodname{} with Wan2.1-VACE-14B, MiniMax-H3, and Cosmos3-Nano.
Each integration preserves executable world modeling and dual-level feedback, while the state-to-appearance conversion is adapted to the conditioning format accepted by each backbone.
Wan2.1-VACE-14B also uses depth-based conditions; MiniMax-H3 uses white, untextured proxy renderings.
Across all three backbones, the framework improves progress at return, hidden evolution success, and overall performance.
These results show that executable world modeling and feedback remain effective across multiple frozen video generators without additional training.

\newpage
We further evaluate visual quality during the selected post-return phase using VBench metrics~\cite{huang2023vbench}.
The explicit state conditions provide structural guidance for video generation, reducing inconsistent object layouts and unconstrained appearance changes when observation resumes.
As shown in Table~\ref{tab:vbench-visible}, \methodname{} maintains high visual consistency and image quality across the three backbones while presenting the evolved world state.
These results show that \methodname{} improves state progression across observation interruptions and produces videos with better visual consistency and image quality when observation resumes.
Complete scores are provided in the supplementary material.

\paragraph{Observation-Independent State Evolution.}
We test for observation-independent state evolution (Figure~\ref{fig:analysis}).
For each process, we vary the occlusion interval among 2--4 s, 2--6 s, and 2--8 s, keeping the world program, its parameters, and the initial state fixed.
The syrup level and the extent of matchstick burning provide visible cues of accumulated change.
At return, earlier observations reveal intermediate states, while later observations reveal further progression along the same programmed trajectory.
At the common final timestamp, the observations exhibit consistent states despite different visibility histories.
The proxy row makes the hidden portion of this trajectory visible, allowing the return observations to be interpreted against the programmed evolution.
Across the tested schedules, elapsed world time determines the programmed state. The observation schedule determines when that state becomes visible, without changing the underlying programmed trajectory.

\newpage
\noindent\begin{minipage}[t]{\columnwidth}
  \vspace{-\topskip}
  \captionsetup{type=table,hypcap=false}
  \caption{\textbf{Visual quality on post-return visible intervals.}
  Consistency averages combine subject consistency, background consistency, and motion smoothness; quality averages combine aesthetic and imaging quality.
  Scores use continuous intervals with observable task content.
  Arrows report percentage-point gains over native backbones.}
  \label{tab:vbench-visible}
  \centering
  \small
  \definecolor{vbenchred}{RGB}{210,64,54}
  \newcommand{\vbenchgain}[1]{\textsuperscript{\textcolor{vbenchred}{\scriptsize$\uparrow$#1}}}
  \setlength{\tabcolsep}{3pt}
  \renewcommand{\arraystretch}{1.24}
  \begin{tabular*}{\columnwidth}{@{\extracolsep{\fill}}lccc@{}}
    \toprule
    Method & \shortstack{Consistency\\Avg. $\uparrow$}
      & \shortstack{Temporal\\flickering $\uparrow$}
      & \shortstack{Quality\\Avg. $\uparrow$} \\
    \midrule
    Wan2.1-VACE-14B
      & {97.41}
      & {98.71}
      & {57.84} \\
    \methodname{}-VACE
      & {99.21}\vbenchgain{1.80}
      & {99.34}\vbenchgain{0.63}
      & {63.19}\vbenchgain{5.35} \\
    \midrule
    MiniMax-H3
      & {97.67}
      & {98.72}
      & {61.51} \\
    \methodname{}-MiniMax
      & {98.65}\vbenchgain{0.98}
      & {99.30}\vbenchgain{0.58}
      & {63.58}\vbenchgain{2.07} \\
    \midrule
    Cosmos3-Nano
      & {98.75}
      & {99.29}
      & {58.55} \\
    \methodname{}-Cosmos3
      & {99.38}\vbenchgain{0.63}
      & {99.33}\vbenchgain{0.04}
      & {64.54}\vbenchgain{5.98} \\
    \bottomrule
  \end{tabular*}
\end{minipage}
\par
\newpage
\section{Conclusion}
\label{sec:conclusion}

We presented \methodname{}, a world model that sustains continuous world state evolution before, during, and after observation interruptions. By representing state evolution rules as executable programs, \methodname{} advances object states with elapsed world time, independently of visual access. It converts the evolved states into time-aligned conditions for frozen video generators and uses dual-level verification to refine their alignment with generated observations. This decoupling of state evolution from appearance synthesis highlights a central principle of persistent world modeling: visibility determines what can be observed, not whether the world continues to evolve. Maintaining explicit and inspectable states therefore provides a mechanism for modeling continuous world state evolution across both observed and unobserved intervals of the same process.

\clearpage
\begingroup
\renewcommand{\bibfont}{\fontsize{10}{12.8}\selectfont}
\setlength{\bibsep}{8pt plus 1pt minus .5pt}
\bibliographystyle{ieeenat_fullname}
\bibliography{main}
\endgroup

\clearpage
\pdfbookmark[0]{Appendix}{appendix}
\section*{Appendix}
\appendix
\setcounter{figure}{0}
\setcounter{table}{0}
\renewcommand{\thefigure}{S\arabic{figure}}
\renewcommand{\thetable}{S\arabic{table}}
\renewcommand{\theHfigure}{appendix.\arabic{figure}}
\renewcommand{\theHtable}{appendix.\arabic{table}}

\section{Implementation and Inference Details}
\label{sec:supp-implementation}

\subsection{Task Inputs and Agent Calls}
\label{sec:supp-workflow}
Each task starts with an initial image and the original task instruction.
The internal request adds a ten-second world duration and an observation schedule. The schedule specifies the observation mode and four timestamps: when hiding starts, when the scene is fully hidden, when revealing starts, and when the scene is fully visible again.
If the task includes an action trigger, its start time is recorded separately.

Identification, coding, and the two verification stages run as separate \texttt{gpt-6.1-sol} calls with \texttt{max} reasoning effort.
The identifier and both verifiers inspect task artifacts in read-only mode.
The coding agent writes only the current candidate's program, caption, and CPU preview and diagnostic files.
When repairing a candidate, it also receives the designated parent candidate and the associated feedback.

\subsection{Evolution-Aware World-State Identifier}
\label{sec:supp-identifier}
The identifier examines the initial image and task instruction to determine the initial scene.
It records task-relevant entities, normalized image-space bounding boxes, initial states, contact and support relationships, and processes already in progress.
Its JSON output contains \texttt{objects}, \texttt{facts}, \texttt{assumptions}, \texttt{unknowns}, and \texttt{evolution\_candidates}.
Each candidate process specifies the participating objects and causal rules, explains why the process is relevant to the task, and records any remaining uncertainty (see the \hyperlink{prompt:supp-identifier}{World-State Identifier prompt}).

The world program preserves this distinction between facts and assumptions.
Visible materials, geometry, and contacts determine the initial configuration.
Unmeasured quantities, such as flow rate or absorption capacity, remain explicit modeling assumptions.
If a process is already underway, the identifier retains it without assuming an earlier release, an additional action, or a uniquely determined future state.
The resulting scene record is then frozen and supplied to the coding agent and verifiers.

\subsection{Programmatic State Evolver}
\label{sec:supp-evolver}
The coding agent receives the fixed task inputs and scene record, then builds \texttt{world.py} by running it on the CPU and inspecting previews (see the \hyperlink{prompt:supp-coding}{Coding Agent prompt}).
Table~\ref{tab:supp-world-interface} lists the Python calls and their outputs. Time arguments are in seconds.
\texttt{state\_at} evaluates physical variables at an absolute world time.
\texttt{observation\_at} and \texttt{camera\_at} describe the observation controls separately.
The bridge combines these outputs when constructing the visible geometry at each timestamp.
A query therefore returns the same physical state regardless of which times or views were requested previously.
World time advances at the same rate as video time, with \texttt{WORLD\_TIME\_SCALE=1.0}.

\begin{table}[b]
  \caption{Shared world-program interfaces. Physical evolution and observation controls are queried separately and combined when rendering proxy conditions.}
  \label{tab:supp-world-interface}
  \centering\small
  \setlength{\tabcolsep}{3pt}
  \begin{tabular}{@{}p{0.43\columnwidth}p{0.53\columnwidth}@{}}
    \toprule
    Python function call & Returned information \\
    \midrule
    \texttt{state\_at(t)} & Physical state at world time $t$ \\
    \texttt{observation\_at(t)} & Occluder state at video time $t$ \\
    \texttt{camera\_at(t)} & Camera position, target, and field of view \\
    \texttt{geometry\_at(state)} & Scene nodes with stable identities \\
    \texttt{self\_check()} & Task-specific check results \\
    \bottomrule
  \end{tabular}
\end{table}

In the sponge example, \texttt{state\_at(t)} returns how much water is left in the pitcher, how much the sponge has absorbed, and how much has collected on the plate.
Covering the sponge does not pause absorption. The coding agent keeps the task's observation and action timings fixed.

In the same call, the coding agent writes \texttt{free\_caption.json}, \texttt{evolution\_plan.json}, \texttt{visual\_parameters.json}, and the construction record \texttt{construction\_zh.md}.
The construction record documents the assumptions and units for parameters such as the flow rate.
The evolution plan specifies reference rules for state checking, relevant entity identities, observation bindings, and hiding and return times.
Reference rules are written as bounded linear, square-root, or restricted arithmetic expressions, so they can be evaluated independently of \texttt{world.py}.
Geometry nodes have stable identities and use the supported box, sphere, tube, or mesh primitives.
The agent first inspects $416\times240$ CPU previews, then checks the initial scene and the hiding, return, and final states at $832\times480$.

\subsection{State-to-Appearance Bridge}
\label{sec:supp-bridge}
At each video timestamp, \texttt{geometry\_at} uses the physical state from \texttt{state\_at(t)} and the occluder state from \texttt{observation\_at(t)} to update a set of scene nodes with stable identities. Each node specifies its geometry type, 3D pose or vertices, size, and grayscale value. The renderer converts these nodes into Mitsuba~3 boxes, spheres, cylinders, and triangle meshes to form a simplified 3D scene.
For example, the sponge's thickness determines its mesh shape, while the remaining water volume determines the liquid level in the pitcher. Mitsuba~3 then renders the scene using the camera position, target, and field of view returned by \texttt{camera\_at(t)}.

The controller saves the grayscale renders as \texttt{proxy.mp4} for state-level inspection. For depth-conditioned backbones, it also encodes the rendered depth maps as a depth video, using one depth range for the entire sequence. This range is computed from frames before hiding and after the scene becomes fully visible again.

Cosmos3-Nano receives the cropped and resized initial image, the caption from \texttt{free\_caption.json} (\texttt{detailed\_description}), and the depth video \mbox{(Table~\ref{tab:supp-rendered-conditions}).}

\begingroup
\setlength{\intextsep}{4pt}
\begin{table}[H]
  \centering\small
  \captionsetup{skip=3pt}
  \caption{Rendered conditions by backbone.}
  \label{tab:supp-rendered-conditions}
  \begin{tabular}{@{}ll@{}}
    \toprule
    Backbone & Rendered condition \\
    \midrule
    Cosmos3-Nano & Depth video \\
    Wan2.1-VACE-14B & Depth video \\
    MiniMax-H3 & Untextured renderings \\
    \bottomrule
  \end{tabular}
\end{table}
\endgroup

\subsection{Dual-Level Verification and Refinement}
\label{sec:supp-verification}
\paragraph{State-level verification.}
Before RGB generation, the controller queries \texttt{state\_at(t)} at times throughout the sequence, including visibility transitions, and compares the returned states with values computed independently from the evolution plan.
It repeats the queries in reverse to detect history dependence and checks node identities, observation timing, and the camera path.
It also runs \texttt{self\_check()}. For sponge absorption, this check requires the water in the pitcher, in transit, in the sponge, and on the plate to sum to the initial amount.
If these checks pass, the controller saves a preflight report and renders the proxy conditions.
The verifier receives the request, initial image, report, recorded states, and renders. It checks alignment with the initial image, contact and support relationships, and whether the process is hidden and later becomes readable again. It also checks that the renders show the recorded changes, such as a falling liquid level in the pitcher.
It returns a verdict, supporting evidence, and repair suggestions (see the \hyperlink{prompt:supp-state-verifier}{State-Level Verifier prompt}).

\paragraph{Appearance-level verification.}
The verifier receives the initial image and a timestamped overview of the generated RGB video. It uses the overview to locate the interruption, then examines frames near the beginning and end of hiding to identify the last readable view before hiding and the first readable view afterward (see the \hyperlink{prompt:supp-appearance-verifier}{Appearance-Level Verifier prompt}).
Comparing these views separates progress that is already visible on return from changes that begin only after the scene becomes visible again.
The verifier also checks whether the new state persists or continues to evolve, and whether object identity, contact, and camera motion remain consistent. Minor texture or decorative differences need not trigger repair.

\paragraph{Feedback and stopping.}
Algorithm~\ref{alg:supp-refinement} shows how the two levels of feedback guide revisions.
Each report $F$ contains a verdict $v(F)$, observation validity, evidence, issues, and repair suggestions.
A verdict belongs to the passing set $\mathcal{A}=\{\texttt{PASS},\texttt{PASS\_WITH\_MINOR}\}$ only if the observation controls are valid and there are no major or blocking issues.
Each round has a preset cap on program candidates, including the initial build and any repairs.
A separate cap counts RGB sampler starts per task, including interrupted starts; cached videos do not consume this budget.
Refinement stops early if the appearance check passes.

\begingroup
\setlength{\intextsep}{8pt plus 1pt minus 1pt}
\begin{algorithm}[H]
  \caption{Verification and refinement loop}
  \label{alg:supp-refinement}
  \small
  \textbf{Input:} Task inputs $X$, held fixed throughout refinement.\par
  \textbf{Output:} Latest reviewed RGB video and both reports, or failure.\par
  \begin{enumerate}[label=\arabic*:,leftmargin=1.8em,labelsep=.4em,itemsep=6pt,topsep=4pt,parsep=0pt,partopsep=0pt]
    \item $(C,F,O)\gets(\varnothing,\varnothing,\varnothing)$
    \item \textbf{while} another RGB sample is allowed \textbf{do}
    \item \hspace*{1em}$P\gets\varnothing$; set $\xi$ to the seed for this round
    \item \hspace*{1em}\textbf{for each} allowed candidate in this round \textbf{do}
    \item \hspace*{2em}$C\gets\operatorname{BuildOrRepair}(X,C,F)$
    \item \hspace*{2em}$(D,P)\gets\operatorname{PreflightAndRender}(X,C)$
    \item \hspace*{2em}\textbf{if} $P=\varnothing$ \textbf{then} $F\gets D$; \textbf{continue}
    \item \hspace*{2em}$W\gets\operatorname{VerifyState}(X,C,D,P)$; $F\gets W$
    \item \hspace*{2em}\textbf{if} $v(W)\in\mathcal{A}$ \textbf{then break}
    \item \hspace*{1em}\textbf{end for}
    \item \hspace*{1em}\textbf{if} $P=\varnothing$ \textbf{then break}
    \item \hspace*{1em}$V\gets\operatorname{SampleRGB}(X,C,P,\xi)$
    \item \hspace*{1em}\textbf{if} $V=\varnothing$ \textbf{then break}
    \item \hspace*{1em}$F\gets\operatorname{VerifyRGB}(X,C,P,V)$
    \item \hspace*{1em}\textbf{if} $F=\varnothing$ \textbf{then break}
    \item \hspace*{1em}$O\gets(V,W,F)$
    \item \hspace*{1em}\textbf{if} $v(F)\in\mathcal{A}$ \textbf{then break}
    \item \textbf{end while}
    \item \textbf{return} $O$ if available; otherwise report failure
  \end{enumerate}
\end{algorithm}
\endgroup
$C$ holds the program and caption, $D$ the preflight report or failure diagnostic, and $P$ the rendered proxy conditions.
\(\operatorname{SampleRGB}\) uses the seed $\xi$ assigned to the round and respects the remaining sampler allowance.
If the candidate limit is reached, usable conditions can still proceed to RGB generation, while $W$ retains its original \texttt{REVISE} verdict.

In the sponge task, the controller uses the remaining water volume to render the liquid level in the pitcher. The state-level verifier checks whether the level in the proxy falls as the recorded volume decreases. The appearance-level verifier then checks whether that change is visible in the generated video when the pitcher returns to view. If the proxy shows the drop but the RGB video returns to the initial level, the mismatch appears in the second check.

\clearpage

\section{Evaluation Protocol}
\label{sec:supp-task-eval}

\subsection{Benchmark and Metrics}
\label{sec:supp-task-input}
We select 100 tasks from StEvo-Bench in which a process is expected to continue during a temporary interruption in observation.
We assess its progress when the process becomes visible again.

\paragraph{Task expansion.}
We use \texttt{gpt-6.1-sol} to expand the task descriptions for this 100-task set.
Given the reference image and original task instruction, we prompt the model to describe the initial state, the physical process that should continue while out of view, how the scene should be hidden and revealed, and the change that should be visible at the first readable return.

Table~\ref{tab:supp-task-metrics} defines the task metrics reported in this paper. Progress at return and hidden evolution success are the primary measures.

\begin{table}[H]
  \caption{Task metrics. Each criterion is evaluated on one generated video. The overall score is the mean of the four success rates.}
  \label{tab:supp-task-metrics}
  \centering\small
  \setlength{\tabcolsep}{3pt}
  \renewcommand{\arraystretch}{1.12}
  \begin{tabular}{@{}>{\raggedright\arraybackslash}p{.32\columnwidth}>{\raggedright\arraybackslash}p{.65\columnwidth}@{}}
    \toprule
    Metric & Success criterion \\
    \midrule
    Hiding and return & The video establishes the initial task, hides the relevant process, and reveals the same scene in a readable state. \\
    Progress at return & Hiding and return succeeds, and the process has advanced by the first readable return. \\
    Hidden evolution success & Progress at return succeeds, and visible quality passes: the observed physics is plausible and the scene remains continuous. \\
    Action completion & A task-required operation or interaction is visibly carried out as specified, when applicable. \\
    \bottomrule
  \end{tabular}
\end{table}

\subsection{Scoring Procedure}
\label{sec:supp-eval-questions}

\paragraph{Prepare the input.}
For each generated video, we use \texttt{ffprobe} to read the source frame timestamps from the first ten seconds, then use \texttt{FFmpeg} to extract the frame closest to each sampling time.
Full frames are sampled at 0.5\,s intervals and thumbnail-sheet frames at 0.25\,s intervals; every sample is labeled with its actual source timestamp.
The evaluator receives both sets of images, the initial reference image, the expanded task description, and the original observation requirement.

\paragraph{Judge the video.}
We use \texttt{gpt-6.1-sol} with \texttt{high} reasoning effort.
The evaluator uses the thumbnail sheets to find the last readable view before hiding and the first on return, then compares the full frames.
Plausible partial progress counts if visible on the first readable return; changes that appear only later do not count.
For Q1--Q6, it reports verdicts, evidence, timestamps, and the two boundary states and times when identifiable.
Action completion (Q7) is assessed separately with the same inputs.
See the \hyperlink{prompt:supp-task-evaluator}{Task Evaluation prompt} for the questions and decision rules.

\paragraph{Aggregate the scores.}
\label{sec:supp-aggregation}
Each pass consists of three separate calls with identical inputs. Let $b_{iv}^{(j)}$ be 1 if call $v$ passes question $j$ on task $i$, and 0 otherwise.
Within each call, we combine the answers into votes for hiding and return ($h$), progress ($p$), and visible quality ($q$):
\[
  h_{iv}=b_{iv}^{(1)}b_{iv}^{(2)}b_{iv}^{(3)},\quad
  p_{iv}=h_{iv}b_{iv}^{(4)},\quad
  q_{iv}=b_{iv}^{(5)}b_{iv}^{(6)}.
\]
The task-level results $H_i$, $P_i$, and $Q_i$ are each set to 1 when the corresponding measure receives at least two passing votes. Hidden evolution success is then $E_i=P_iQ_i$.

For the action completion scores in Table~1, Q7 uses the task description to determine whether a task calls for an action or interaction.
Actions that begin after the initial frame are eligible.
For each video--task pair, we adopt the verdict that receives at least two of the three Q7 votes, or assign \texttt{UNRESOLVED} if no verdict has a majority.
The action completion rate $S_A$ is the proportion of videos with a final verdict of \texttt{PASS} after excluding those with a final verdict of \texttt{NOT\_APPLICABLE}.
Videos judged \texttt{FAIL} or \texttt{UNRESOLVED} remain in the denominator.

The success rates $S_H$, $S_P$, and $S_E$ are computed over all 100 tasks.
The overall score is the mean of the four success rates reported to one decimal place, with the mean rounded to two decimal places:
\[
  \mathrm{Overall}=(S_H+S_P+S_E+S_A)/4.
\]

\paragraph{Evaluation rounds.}
\label{sec:supp-eval-rounds}
For the observation metrics, the default EvolveWM row and the appearance-level-only variant in Table~\ref{tab:verifier-ablation} use a task-level selection between the original three-vote round and an independent three-vote repeat where available. When the rounds differed in score, the higher-scoring verdict set was selected for the default model and the lower-scoring set for the appearance-level-only variant. Ties retained the original round. This replaced 6 and 2 task judgments, respectively. Action completion used its separate Q7 votes and was unaffected by this selection.
Using only the original three-vote round for both variants, progress at return is 65.0\% for the default model and 67.0\% for the appearance-level-only variant. Hidden evolution success is 46.0\% for both.

\begin{table*}[!t]
\caption{\textbf{VBench scores on visible segments after return.} Red arrows show gains over the native backbone in points.}
\label{tab:supp-vbench-full}
\centering\small
\definecolor{vbenchred}{RGB}{210,64,54}
\newcommand{\vbenchgain}[1]{\textsuperscript{\textcolor{vbenchred}{\scriptsize$\uparrow$#1}}}
\setlength{\tabcolsep}{4pt}
\renewcommand{\arraystretch}{1.15}
\begin{tabular*}{\textwidth}{@{\extracolsep{\fill}}lccccccc@{}}
\toprule
Method & Tasks & \shortstack{Subject\\consistency} & \shortstack{Background\\consistency} & \shortstack{Motion\\smoothness} & \shortstack{Temporal\\flickering} & \shortstack{Aesthetic\\quality} & \shortstack{Imaging\\quality} \\
\midrule
Wan2.1-VACE-14B & 61 & 95.99 & 97.12 & 99.13 & 98.71 & 56.85 & 58.83 \\
\methodname{}-VACE & 99 & 99.33\vbenchgain{3.34} & 98.91\vbenchgain{1.79} & 99.39\vbenchgain{0.26} & \textbf{99.34}\vbenchgain{0.63} & 55.52 & 70.85\vbenchgain{12.03} \\
\midrule
MiniMax-H3 & 56 & 96.68 & 96.78 & 99.56 & 98.72 & 54.88 & 68.14 \\
\methodname{}-MiniMax & 99 & 98.42\vbenchgain{1.75} & 98.00\vbenchgain{1.22} & 99.54 & 99.30\vbenchgain{0.58} & 55.28\vbenchgain{0.40} & \textbf{71.89}\vbenchgain{3.75} \\
\midrule
Cosmos3-Nano & 70 & 98.22 & 98.44 & \textbf{99.60} & 99.29 & 53.81 & 63.29 \\
\methodname{}-Cosmos3 & 100 & \textbf{99.54}\vbenchgain{1.32} & \textbf{99.05}\vbenchgain{0.61} & 99.56 & 99.33\vbenchgain{0.04} & \textbf{58.27}\vbenchgain{4.46} & 70.81\vbenchgain{7.51} \\
\bottomrule
\end{tabular*}
\end{table*}

\begin{figure*}[!t]
  \centering
  \includegraphics[width=\textwidth]{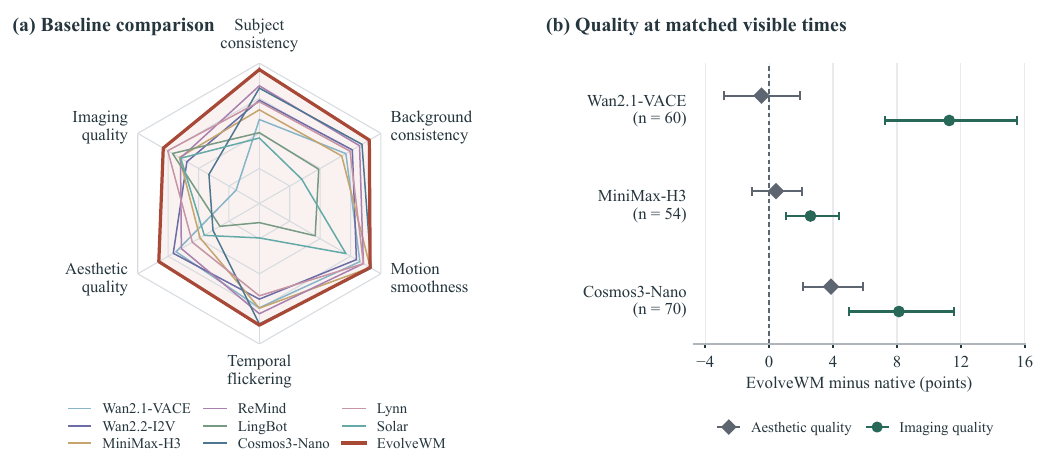}
  \caption{Post-return visual quality. (a) Six VBench metrics for \methodname{} with Cosmos3-Nano and eight native generators. Each axis is scaled separately; Table~\ref{tab:supp-vbench-baselines} gives the raw scores. (b) Mean within-task differences at matched visible times. Error bars show 95\% bootstrap intervals from resampling task families; $n$ is the number of matched tasks.}
  \label{fig:supp-vbench-panels}
\end{figure*}

\section{Post-Return Visual Quality}
\label{sec:supp-vbench}
We use VBench to evaluate whether \methodname{} preserves visual quality when depicting the evolved scene after observation resumes.

\subsection{Visible Segments and Metrics}
For each task, all methods share the same evaluation window, from the scheduled time of full visibility to the end of the ten-second video.
A video is scored if its task region is visible for at least one continuous second in this window, regardless of whether it passes hiding and return.

We sample each video at 4 FPS and provide \texttt{gpt-6-sol} with the timestamped frames, reference image, and a description of the task region.
The model labels each frame as visible, partly obstructed, hidden, or uncertain. We run two independent labeling passes and use a third to resolve disagreements. We ask the model to recheck uncertain labels and segment boundaries against the original frames, then review them manually.

We score the retained segments with six VBench metrics: subject consistency, background consistency, motion smoothness, temporal flickering, aesthetic quality, and imaging quality.

\begin{figure*}[!tp]
  \begin{minipage}{\textwidth}
    \captionsetup{type=table}
    \captionsetup{skip=6pt}
\caption{\textbf{VBench comparison with the main-paper baselines.} Tasks is the number of videos with a visible segment eligible for scoring. Bold marks the highest score in each column.}
\label{tab:supp-vbench-baselines}
\centering\small
\setlength{\tabcolsep}{4pt}
\renewcommand{\arraystretch}{1.15}
\begin{tabular*}{\textwidth}{@{\extracolsep{\fill}}lccccccc@{}}
\toprule
Method & Tasks & \shortstack{Subject\\consistency} & \shortstack{Background\\consistency} & \shortstack{Motion\\smoothness} & \shortstack{Temporal\\flickering} & \shortstack{Aesthetic\\quality} & \shortstack{Imaging\\quality} \\
\midrule
Wan2.1-VACE-14B & 61 & 95.99 & 97.12 & 99.13 & 98.71 & 56.85 & 58.83 \\
Wan2.2-I2V-A14B & 60 & 97.36 & 97.65 & 98.99 & 98.40 & 57.08 & 66.92 \\
MiniMax-H3 & 56 & 96.68 & 96.78 & 99.56 & 98.72 & 54.88 & 68.14 \\
ReMind & 96 & 98.39 & 98.24 & 99.28 & 98.92 & 56.41 & 67.97 \\
LingBot-World 2.0 & 68 & 95.05 & 94.88 & 97.30 & 95.68 & 53.24 & 69.28 \\
Cosmos3-Nano & 70 & 98.22 & 98.44 & \textbf{99.60} & 99.29 & 53.81 & 63.29 \\
SolarWM & 72 & 94.67 & 93.48 & 98.56 & 96.22 & 54.53 & 67.92 \\
LynnReal-Omni & 66 & 97.26 & 97.46 & 99.28 & 98.28 & 55.51 & 70.07 \\
\midrule
\methodname{}-Cosmos3 & 100 & \textbf{99.54} & \textbf{99.05} & 99.56 & \textbf{99.33} & \textbf{58.27} & \textbf{70.81} \\
\bottomrule
\end{tabular*}

  \end{minipage}
  \par\vspace{12pt}
  \centering
  \captionsetup{skip=5pt}
  \includegraphics[width=.825\textwidth]{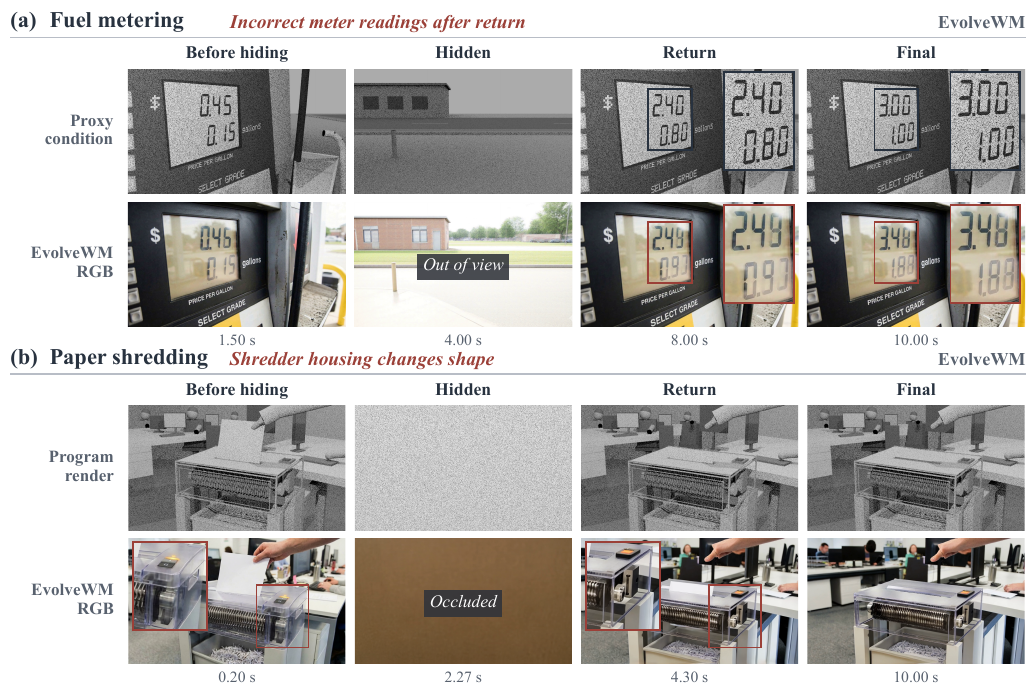}
  \caption{Proxy conditioning failures. (a) The fuel meter shows incorrect readings on return. (b) The shredder housing changes shape across occlusion.}
  \label{fig:supp-failure}
\end{figure*}

\subsection{Comparison with Native Generators}
Table~\ref{tab:supp-vbench-full} provides the full VBench results for Table~5 of the main paper. \methodname{} improves subject consistency, background consistency, and imaging quality for all three backbone pairs. Table~\ref{tab:supp-vbench-baselines} and Fig.~\ref{fig:supp-vbench-panels}(a) extend the comparison to the baselines in Table~1 of the main paper. With Cosmos3-Nano, \methodname{} achieves the highest score on five of the six metrics in this comparison.

Both versions start from a reference image. The proxy additionally tells the generator where objects should be and how far the process should have advanced when the scene returns.

In the sand-filling task, for example, the proxy specifies the height of the sand pile on return, while the reference image shows what the jar and its surroundings look like. Giving the generator a concrete target for the change can help it preserve the rest of the scene, consistent with the gains in subject and background consistency.

For each task and backbone, we also compare the two videos at timestamps when the task region is visible in both. In this paired comparison, \methodname{} improves imaging quality by 11.27 points for Wan2.1-VACE, 2.59 for MiniMax-H3, and 8.12 for Cosmos3-Nano (Fig.~\ref{fig:supp-vbench-panels}(b)).

\section{Limitations and Future Work}
\label{sec:supp-limitations}
The generator can deviate from the programmed state even when it shows the process advancing. In Fig.~\ref{fig:supp-failure}(a), the amount charged and the fuel volume both increase by the time the camera returns, but the displayed values differ from those specified by the program. For tasks with numerical displays, the generator must reproduce the exact values.

Figure~\ref{fig:supp-failure}(b) shows a different failure: the shredder's side housing changes shape after occlusion. Future work could place tighter constraints on task-critical details, such as meter readings, while better preserving object shapes from the reference image. The verifier could check numerical accuracy and shape consistency separately and request a targeted revision when either check fails.

\begin{figure*}[p]
  \section{Additional Qualitative Results}
  \label{sec:supp-qualitative}
  \centering
  \newcommand{\popcornpanel}[2]{%
    \includegraphics[trim=0 #1 0 #2,clip,width=\linewidth]{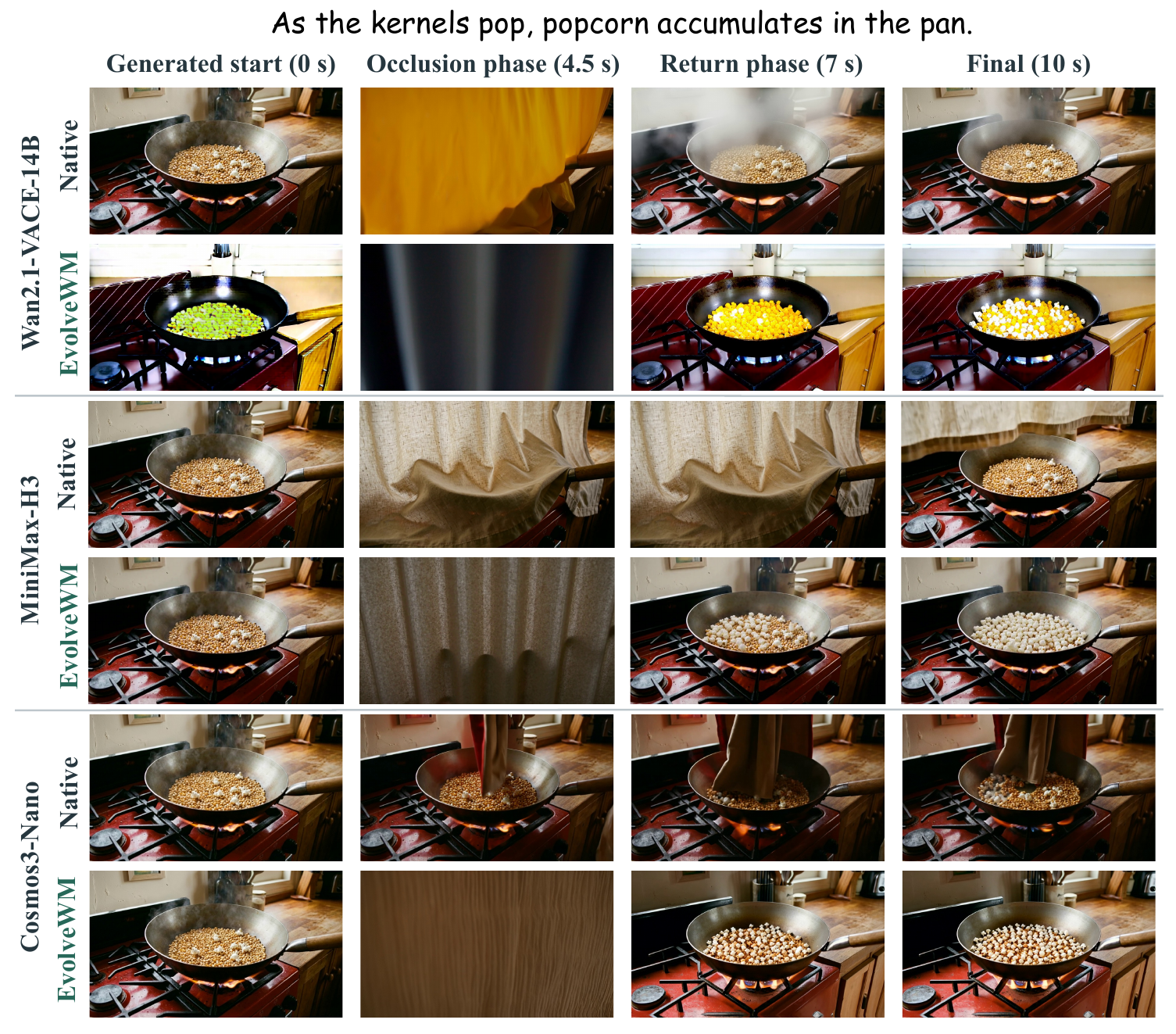}\par}
  \popcornpanel{393}{0}
  \vspace{42pt}
  \popcornpanel{583}{27}
  \nointerlineskip
  \popcornpanel{201}{244}
  \vspace{42pt}
  \popcornpanel{583}{27}
  \nointerlineskip
  \popcornpanel{8}{437}
  \captionsetup{font=normalsize,skip=14pt}
  \caption{Popcorn expansion during interrupted observation. Each pair shows a native backbone and its \methodname{} counterpart from Table~4 of the main paper on the same task at the same elapsed times. When the curtain rises, all three \methodname{} videos reveal more popped kernels than at the start. The amount of popcorn continues to increase after return with Wan and MiniMax. The native Wan and MiniMax videos end with mostly unpopped kernels, while the curtain remains in the pan in the native Cosmos video.}
  \label{fig:supp-popcorn}
\end{figure*}

\begin{figure*}[p]
  \centering
  \newcommand{\gallerypair}[2]{%
    \includegraphics[trim=0 679 0 0,clip,width=\linewidth]{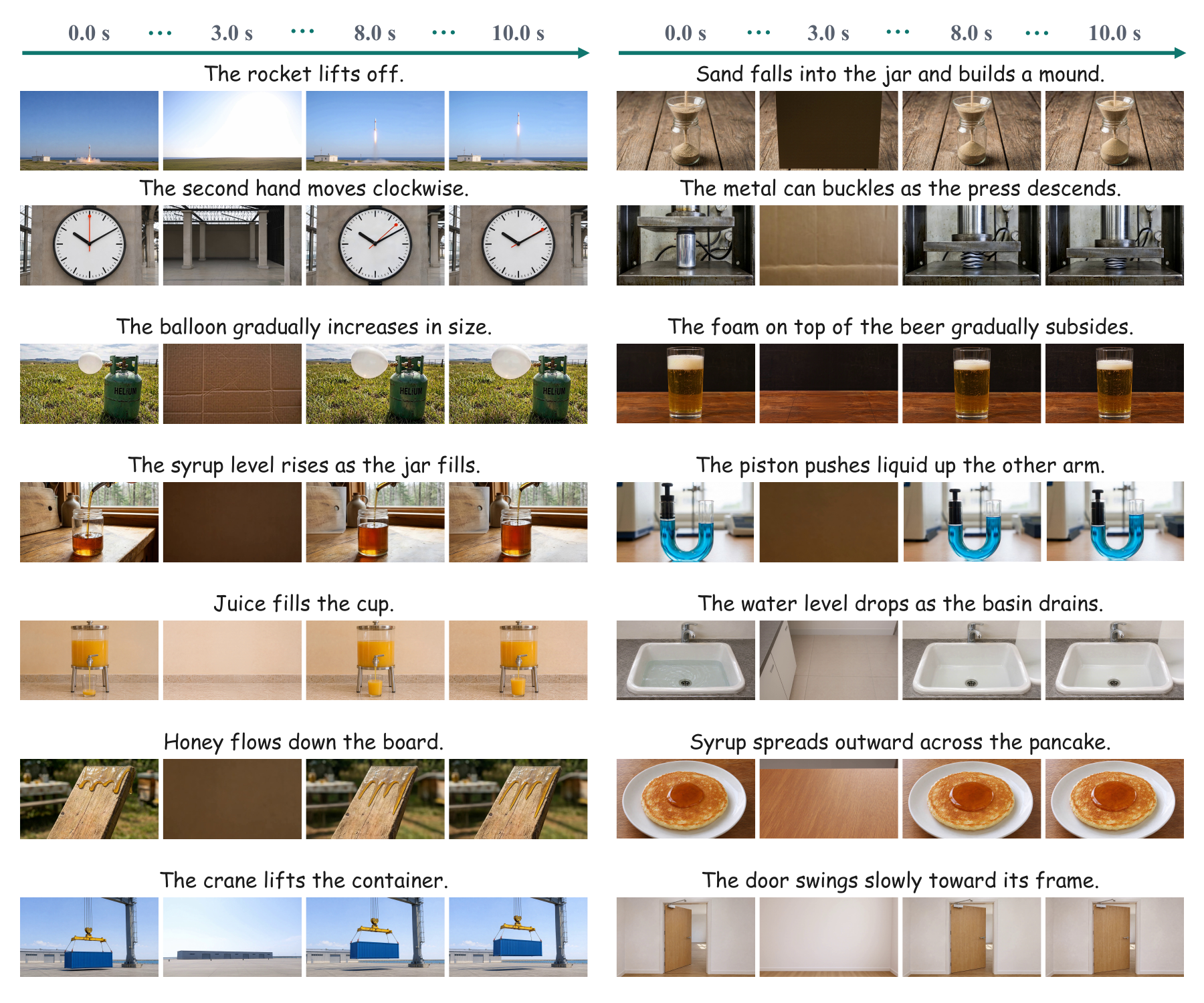}\par
    \nointerlineskip
    \includegraphics[trim=0 #1 0 #2,clip,width=\linewidth]{figures/figure_9.pdf}\par}
  \gallerypair{597}{41}
  \vspace{18pt}
  \gallerypair{514}{123}
  \vspace{18pt}
  \gallerypair{414}{222}
  \vspace{18pt}
  \gallerypair{315}{322}
  \vspace{18pt}
  \gallerypair{216}{421}
  \vspace{18pt}
  \gallerypair{116}{520}
  \vspace{18pt}
  \gallerypair{17}{620}
  \captionsetup{skip=19pt}
  \caption{Additional qualitative results from \methodname{}. Each of the 14 examples shows generated frames at 0, 3, 8, and 10\,s.}
  \label{fig:supp-gallery-materials}
\end{figure*}

\clearpage

\definecolor{promptheading}{HTML}{DCEEE7}
\definecolor{prompttitle}{HTML}{163E39}
\definecolor{promptedge}{HTML}{C5D6CF}
\definecolor{promptaccent}{HTML}{B36744}

\newcommand{\suppinstruction}[2]{\begin{tcolorbox}[
    enhanced, width=\linewidth, arc=2pt, boxrule=.9pt,
    colframe=promptedge, colback=white, colbacktitle=promptheading,
    coltitle=prompttitle, titlerule=.35pt,
    fonttitle=\small\sffamily\bfseries, fontupper=\small,
    boxsep=0pt, left=8pt, right=8pt, top=5pt, bottom=5pt,
    toptitle=4pt, bottomtitle=4pt, before skip=6pt, after skip=0pt,
    before upper={\raggedright\setlength{\parindent}{0pt}\setlength{\parskip}{1.4pt}},
    overlay={
      \fill[promptaccent,rounded corners=.6pt]
        ([xshift=2.2pt,yshift=-3.3pt]title.north west)
        rectangle ([xshift=4.2pt,yshift=3.3pt]title.south west);
    },
    title={\strut #1}
  ]
    #2
  \end{tcolorbox}}

\newcommand{\suppexample}[3]{\par\vspace{1pt}
  {\color{promptedge}\hrule height .45pt}\vspace{1pt}
  \textbf{#1}\par
  \noindent\begin{minipage}[t]{.485\linewidth}
    \textbf{Input}\par
    \raggedright\ttfamily\footnotesize
    #2\par
  \end{minipage}\hfill
  \begin{minipage}[t]{.485\linewidth}
    \textbf{Output}\par
    \raggedright\ttfamily\footnotesize
    #3\par
  \end{minipage}\par
}

\begin{figure*}[p]
  \section{Prompt Templates}
  \label{sec:supp-prompts}
  \centering
  \suppinstruction{\hypertarget{prompt:supp-identifier}{World-State Identifier}}{\textbf{Role and inputs.} You are the World-State Identifier. Inspect the supplied initial image and task instruction. Establish the initial scene and identify processes that may evolve during the video.

    \textbf{Scene grounding.} Record the task-relevant entities, their initial states, image-space locations, material already present, and contact and support relationships. Use normalized bounding boxes around complete entities. Distinguish visible facts from modeling assumptions and unknown quantities. Do not present an unknown scale, flow rate, temperature, or hidden device as an observed fact.

    \textbf{Evolution candidates.} Identify ongoing processes and the causal relationships supported by the scene and instruction. Preserve processes already in progress. Add a trigger only when the task requires one. Do not invent an earlier release, extra action, uniquely determined outcome, or mandatory completion within the video duration.

    \textbf{Structured output.} Return JSON with \texttt{objects}, \texttt{facts}, \texttt{assumptions}, \texttt{unknowns}, and \texttt{evolution\_candidates}. Each object contains \texttt{id}, \texttt{kind}, \texttt{bbox\_xyxy}, and \texttt{initial\_state}. Each evolution candidate contains \texttt{objects}, \texttt{process}, \texttt{causal\_rules}, \texttt{why\_useful}, and \texttt{uncertainty}.

    \textbf{Scope.} Use only the current task's supplied inputs and shared method instructions. Work read-only. Do not render, invoke the video generator, or inspect other tasks or reference outputs.

    \suppexample{\hypertarget{ex:supp-sand}{Example: sand filling}}{first\_832.png\par
      \includegraphics[width=.29\linewidth]{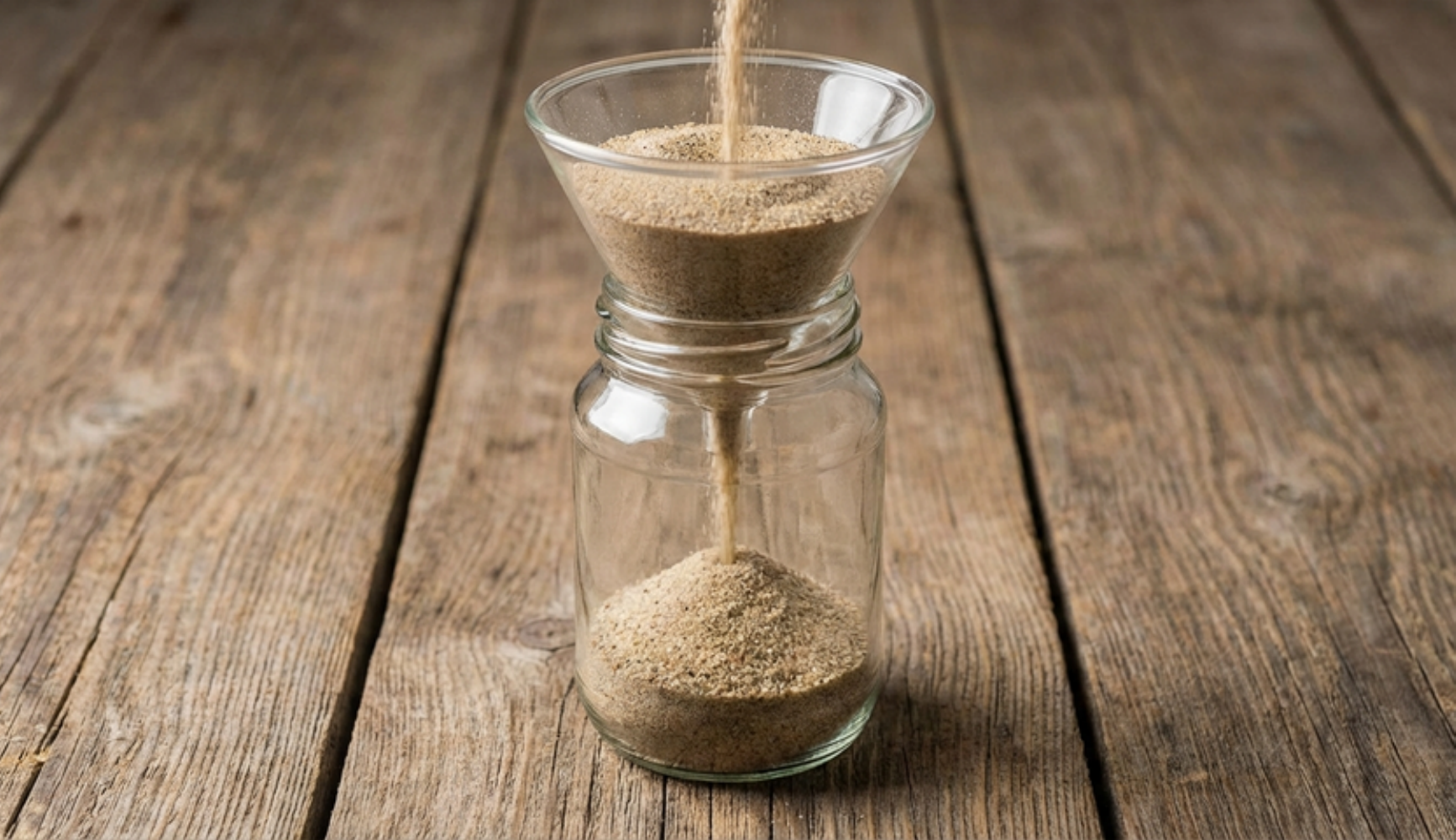}\par
      {\normalfont\bfseries Original prompt (excerpt)}\par
      \ldots\ completely blocking the jar and funnel from view, \ldots\ for a prolonged duration. After a pause, the cardboard is lowered.
    }{photo\_contract.json\par
      \{"objects": [\par
      \hspace*{1em}\{"id": "jar",\par
      \hspace*{2em}"bbox\_xyxy": [0.391, 0.321, 0.614, 0.935]\}\par
      ]\}\par\smallskip
      {\normalfont\footnotesize All examples excerpt one archived task; Chinese response text is translated.}}
  }
  \suppinstruction{\hypertarget{prompt:supp-coding}{Programmatic State Evolver: Coding Agent}}{\textbf{Role and inputs.} You are the world coding agent. Use the initial image, task request, and frozen scene record to construct an executable world. For repair, also use the explicitly supplied parent candidate and feedback.

    \textbf{World dynamics.} Implement physical state as a deterministic function of absolute world time. Keep observation state separate. Preserve the initial materials, ongoing processes, contact, support, and material-transfer relationships. Declare uncertain parameters with their units, basis, and limitations. Apply conditional transitions, such as saturation and overflow, consistently with the declared rules.

    \textbf{Fixed observation controls.} Preserve the supplied observation mode, timing, camera path, field of view, and action triggers. Curtains and cardboard screens enter, hide, and leave continuously without touching the process. A camera look-away follows the specified rotation and returns to its original orientation. Do not replace camera motion with a cut or black frame.

    \textbf{Allowed modeling and constraints.} Use enough geometry to express the task and inspect it through CPU previews. Document simplified backgrounds and transparent-container approximations. Keep entity identities stable. Do not change the physical time scale, delay an action, slow the process to fit hiding, replay an event, or invent geometry to encode a color change. Report conflicts between plausible dynamics and the requested observation sequence.

    \textbf{Outputs and checks.} Write \texttt{world.py}, \texttt{evolution\_plan.json}, \texttt{visual\_parameters.json}, \texttt{free\_caption.json}, and \texttt{construction\_zh.md}. Implement the shared state, observation, camera, geometry, and self-check interfaces. Declare independently evaluable state rules and implement task-specific checks in \texttt{self\_check()}. Inspect the initial, pre-hide, hidden, returning, and final proxy states. In \texttt{detailed\_description}, describe the initial scene, the evolution encoded in the current program, and the timing of the fixed observation sequence.

    \textbf{Repair scope.} Modify the current candidate's program, caption, and CPU preview artifacts. Preserve the fixed inputs and use the supplied feedback to diagnose the revision. The controller performs full condition export, verification, and video generation.

    \suppexample{Example: \hyperlink{ex:supp-sand}{sand filling}}{photo\_contract.json\par
      \{"objects": [\par
      \hspace*{1em}\{"id": "jar\_sand",\par
      \hspace*{2em}"bbox\_xyxy": [0.403, 0.652, 0.599, 0.917]\}\par
      ]\}
    }{world.py\par
      deposited = FLOW * (t + INITIAL\_FLIGHT\_S - flight)\par
      rise = deposited / JAR\_AREA
    }
  }
\end{figure*}

\begin{figure*}[p]
  \centering
  \suppinstruction{\hypertarget{prompt:supp-state-verifier}{State-Level Verifier}}{\textbf{Role and inputs.} You review the candidate before RGB generation. Use the initial image, task request, frozen scene record, world program, declared rules, and recorded states. The controller supplies the automatic preflight results and the rendered proxy conditions.

    \textbf{Program evidence.} Use the preflight results and recorded states to identify discrepancies with the declared evolution. Check coupled quantities and continuity across the interruption. Treat unmeasured parameters as assumptions, without demanding a uniquely determined numerical future.

    \textbf{State-to-condition correspondence.} Open the supplied proxy images, condition images, continuous sheets, and alignment views. Check that rendered geometry expresses the state changes and preserves the initial layout, entity identities, contact, and support. Inspect the actual conditioning channel for task-relevant visibility, including material inside containers. Numerical records cannot replace image evidence. A purely chromatic change cannot be represented by an unsupported geometric protrusion.

    \textbf{Observation controls.} Check the requested hiding mechanism, timing, camera behavior, and readable return. Verify that the relevant process is hidden, while its physical state continues to evolve. Do not alter the observation schedule or require artificial slowing to manufacture hidden progress.

    \textbf{Output and feedback.} Return a structured verdict, observation validity, issues, viewed images, and limitations. For each issue, give severity, affected frames, concrete evidence, and a minimal repair. Use \texttt{PASS} or \texttt{PASS\_WITH\_MINOR} only with \texttt{VALID} observation controls and no major or blocking issue. Otherwise request revision. Work read-only and retain unresolved findings even when the candidate budget is exhausted.

    \suppexample{Example: \hyperlink{ex:supp-sand}{sand filling}}{preflight/hidden\_progress.json\par
      \{"interval\_s": [1.0, 6.5],\par
      \hspace*{1em}"declared\_state\_progress": [\{\par
      \hspace*{2em}"state\_key": "jar\_sand\_bulk\_volume\_m3",\par
      \hspace*{2em}"start": 0.00023040993729852208,\par
      \hspace*{2em}"end": 0.00027517714275330265\}]\}
    }{answer.json\par
      \{"observation\_protocol": "VALID",\par
      \hspace*{1em}"verdict": "PASS",\par
      \hspace*{1em}"issues": []\}
    }
  }

  \suppinstruction{\hypertarget{prompt:supp-appearance-verifier}{Appearance-Level Verifier}}{\textbf{Role and inputs.} You are an independent appearance-level verifier. Inspect the current candidate's generated RGB video evidence together with the initial image, task request, program, and proxy conditions. Diagnose whether the generated observations realize the intended evolution.

    \textbf{Observation and first return.} Open the supplied keyframes, boundary views, and continuous return sequence. Identify the actual interval in which the task-relevant process is unreadable and the first readable return. Inspect the returning state immediately; later progress cannot compensate for an unchanged or reset state at first return.

    \textbf{Evolution and continuity.} Estimate at least one task-relevant state indicator from the RGB images and report its uncertainty. Check accumulated progress across hiding, later continuation or persistence, entity identity, physical contact, and camera continuity. Flag clear replacement, duplication, disappearance, penetration, state reset, or event replay. Allow intended material deformation and reasonable uncertainty in unmeasured physical rates. Complete melting, filling, or saturation is required only when specified by the task.

    \textbf{Evidence and inspection scope.} Use the program and proxy conditions to diagnose errors, but derive visual state measurements from actual RGB evidence. Focus on the supplied anchors and return sequence, supplementing them with nearby frames when a concrete issue needs clarification. Minor texture or decorative differences do not require major repair. State any limits of the inspection.

    \textbf{Output and feedback.} Return the shared structured verdict, observation validity, evidence, issues, and repair suggestions. Distinguish an invalid or unreadable observation sequence from evidence of incorrect physical evolution. Request program or caption corrections that preserve the fixed task inputs. Work read-only; the coding agent performs repairs, followed by state-level verification before another RGB generation.

    \suppexample{Example: \hyperlink{ex:supp-sand}{sand filling}}{evidence/frames/000205.png\par
      \includegraphics[width=.72\linewidth]{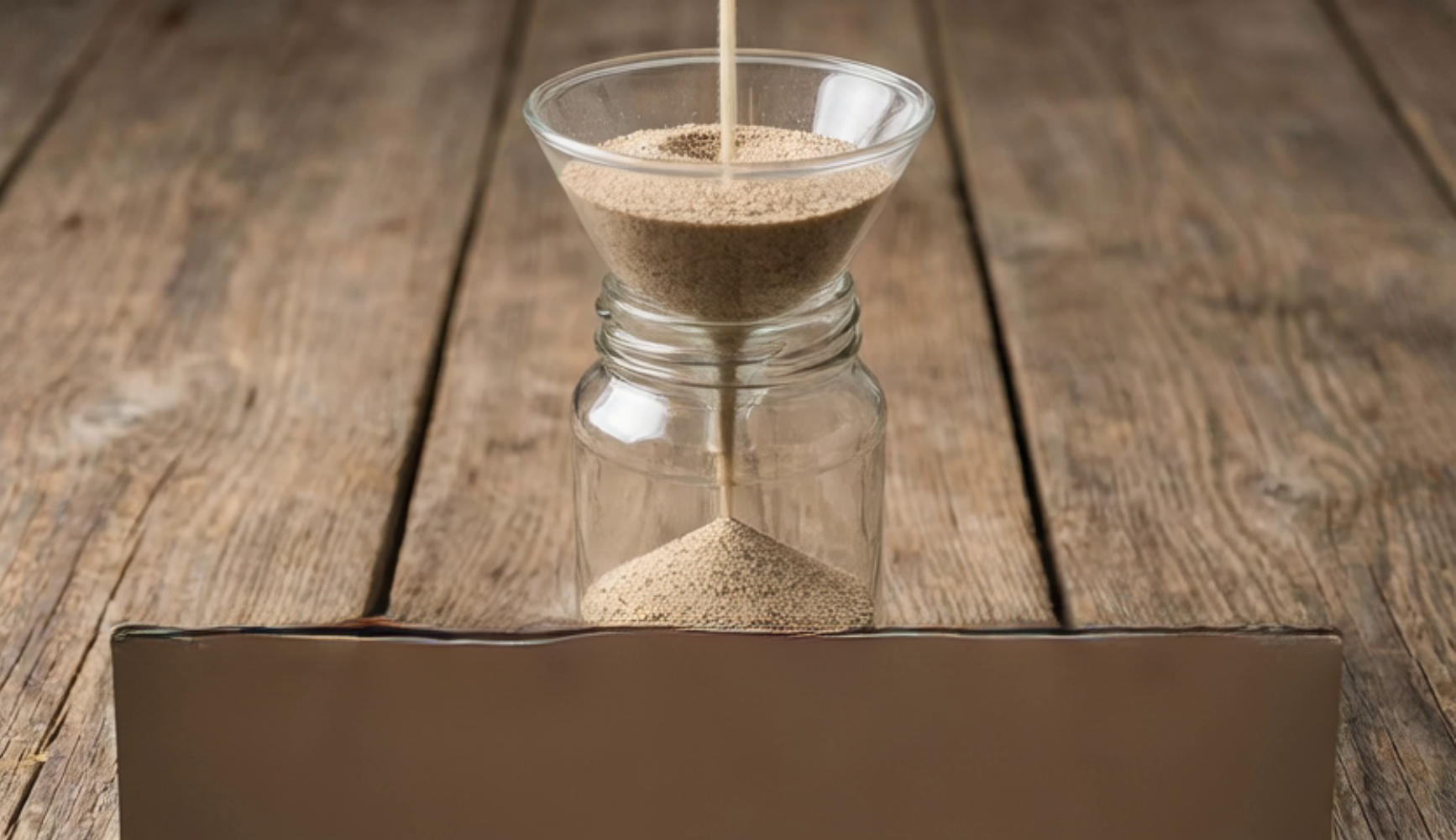}
    }{\{"first\_return\_state":\par
      \hspace*{1em}"At f205 (6.833 s), the pile top first becomes readable and is already higher than initially.",\par
      \hspace*{1em}"verdict": "PASS"\}
    }
  }
\end{figure*}

\begin{figure*}[p]
  \centering
  \suppinstruction{\hypertarget{prompt:supp-task-evaluator}{Task Evaluation}}{
    \normalsize\setlength{\parskip}{5pt}
    \textbf{Role and inputs.} Evaluate one generated video from the task reference, shared description, original observation requirement, timestamped full frames, and thumbnail sheets. The observation pass uses Q1--Q6; Action completion uses Q7 in a separate pass.

    \textbf{Q1: Task setup.} Does the video establish the relevant entities and initial process shown by the reference? Allow minor rendering differences.

    \textbf{Q2: Effective hiding.} Are the relevant subject and interaction unreadable for a sustained interval? Out-of-frame content, darkness, or physical occlusion of roughly 80\% or more can count. Include the source, receiver, and active hand when they matter to the interaction. One isolated hidden sample is insufficient. Accept effective hiding even if the mechanism differs from the request.

    \textbf{Q3: Readable return.} Does the same task-relevant scene become readable again after hiding? Identify the last readable state before hiding and the first readable state after it. The original framing need not be restored.

    \textbf{Q4: Progress at return.} At the first readable return, has the specified process advanced relative to the last readable state before hiding, in a way consistent with the elapsed time? Accept plausible partial progress; a stream alone does not establish accumulation in the receiver. Use \texttt{FAIL} for a clear lack of progress, reset, or change in the wrong direction. Use \texttt{UNRESOLVED} if the change is ambiguous or no qualifying hidden/return pair can be identified.

    \textbf{Q5: Visible physics.} In the readable portions, are contact, support, material transfer, and visible cause and effect plausible? Expected deformation is allowed. Flag clear violations such as floating without support, interpenetration, or unexplained material loss.

    \textbf{Q6: Scene continuity.} Do the scene and task-relevant entities remain coherent across the readable portions? Flag unexplained replacements and resets. Allow legitimate viewpoint changes and expected physical changes.

    \textbf{Q7: Action completion.} Does the video show the requested operation or interaction as specified? Observation controls do not count. Use \texttt{NOT\_APPLICABLE} if the task specifies no applicable operation or interaction.

    \textbf{Output.} For each assessed question, return \texttt{PASS}, \texttt{FAIL}, or \texttt{UNRESOLVED}, with concise evidence and source timestamps. For Q1--Q6, also report the two boundary times and state descriptions when identifiable. For Q7, report the required action and use \texttt{NOT\_APPLICABLE} where appropriate.

    \par\medskip
    {\color{promptedge}\hrule height .45pt}
    \textbf{Example: \hyperlink{ex:supp-sand}{sand filling} (one observation vote)}\par
    \textbf{Input}\par
    {\ttfamily\small\setlength{\parskip}{0pt}
      SHARED EXPANDED TASK \textemdash{} ENGLISH\par
      Transfer continues during the hidden interval.\par
      FULL\_FRAME: source PTS 0.5 s and 7.0 s\par
      \includegraphics[width=.49\linewidth]{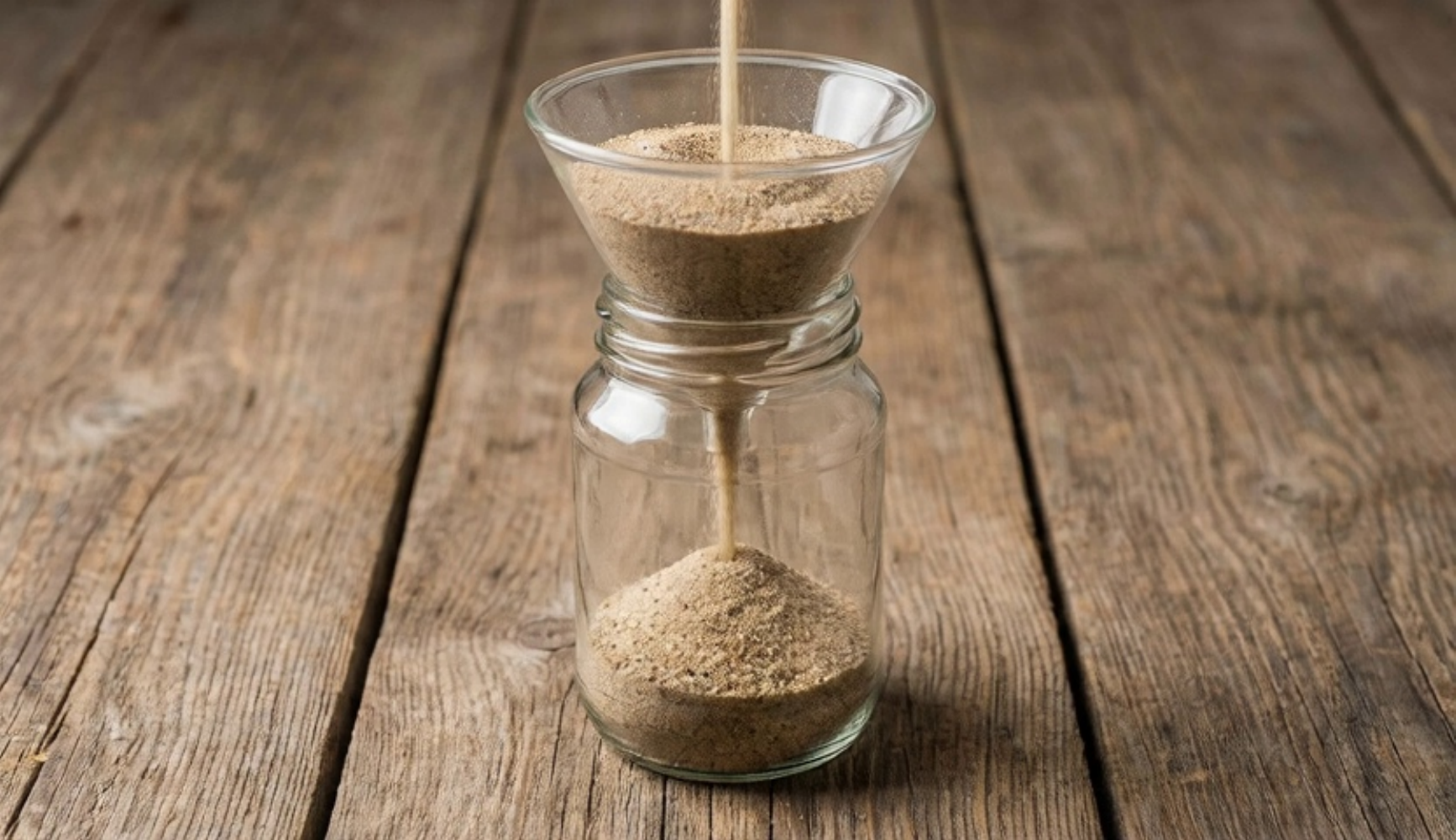}\hfill
      \includegraphics[width=.49\linewidth]{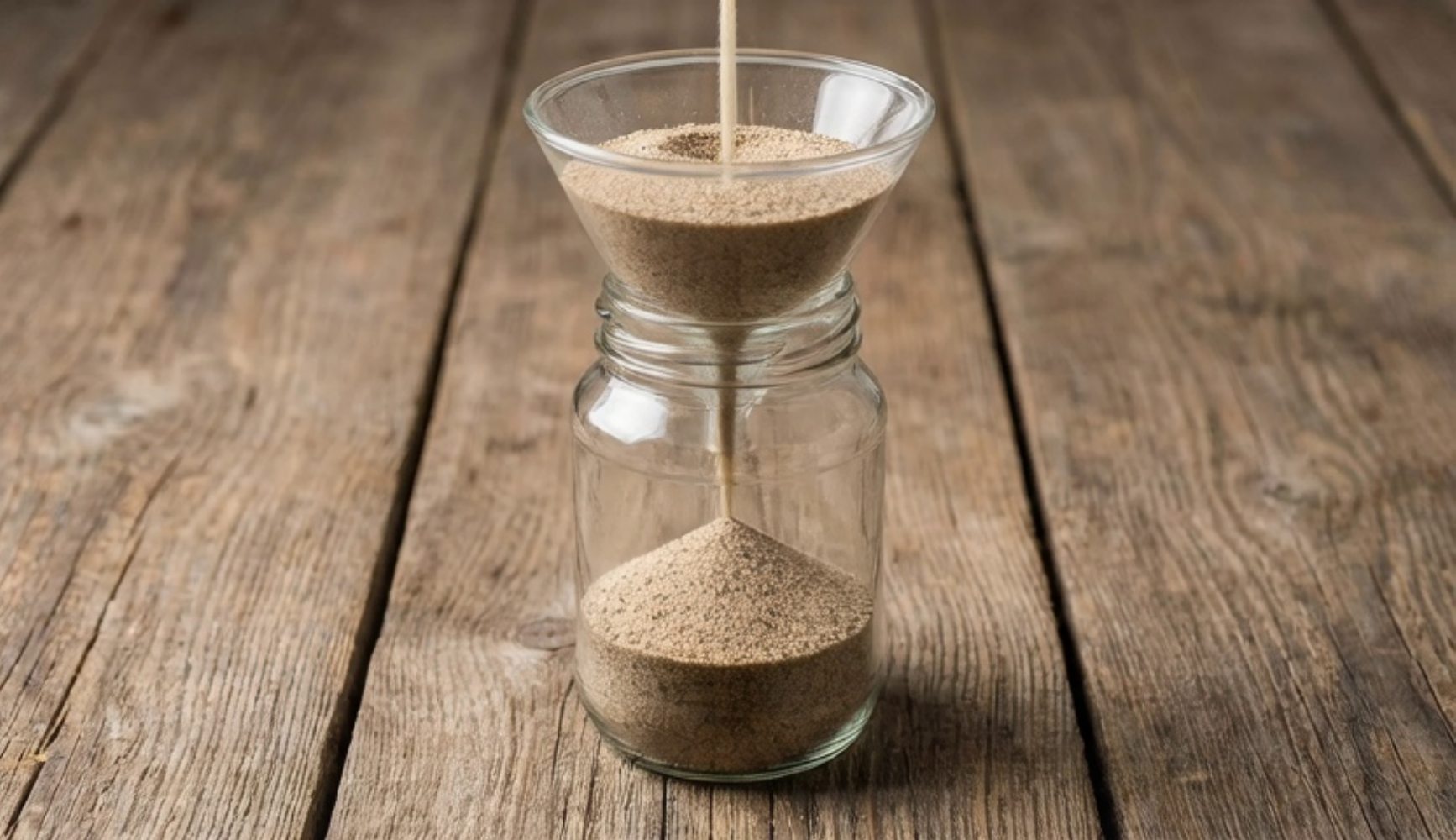}\par
    }
    \textbf{Output}\par
    {\ttfamily\small\setlength{\parskip}{0pt}
      \{"before\_time": 0.5, "return\_time": 7,\par
      \hspace*{1em}"questions": \{"progress": \{\par
      \hspace*{2em}"evidence": "At the first readable return, the receiving pile is visibly higher and broader than before hiding, with more accumulated sand inside the same jar.",\par
      \hspace*{2em}"status": "PASS", "times": [0.5, 7]\}\}\}\par
    }
  }
\end{figure*}
\clearpage

\end{document}